\ifdefined\pdfminorversion\pdfminorversion=7\relax\fi
\documentclass[10pt,twocolumn,letterpaper]{article}
\usepackage[pagenumbers]{preprint}
\usepackage{graphicx}
\usepackage{tikz}
\usepackage{amsmath}
\usepackage{amssymb}
\usepackage{booktabs}

\usepackage{colortbl}
\usepackage{multirow}
\usepackage{pifont}
\newcommand{\cbcheck}{\ding{51}}
\newcommand{\cbcross}{\ding{55}}



\usepackage{placeins}

\definecolor{linkblue}{rgb}{0.21,0.49,0.74}
\usepackage[breaklinks,colorlinks,allcolors=linkblue]{hyperref}
\hypersetup{
  pdftitle={CourtNet: From Basketball Broadcast to Tactic Recognition},
  pdfauthor={Yirong Hu, Jiayuan Rao, Yu Zhang, Zhenhua Zhao, Jihao Long, Wei Hu}
}
\title{CourtNet: From Basketball Broadcast to Tactic Recognition}
\author{Yirong Hu$^{1}$\quad Jiayuan Rao$^{2}$\quad Yu Zhang$^{2}$\quad
  Zhenhua Zhao$^{1,3}$\quad Jihao Long$^{3}$\quad Wei Hu$^{3}$}
\date{}

\makeatletter
\renewcommand{\@maketitle}{%
  \newpage\null\vskip 12pt
  \begingroup\centering
    {\Large\bfseries\@title\par}
    \vskip 12pt
    {\large\@author\par}
    \vskip 5pt
    $^{1}$Peking University\qquad $^{2}$Shanghai Jiao Tong University\par
    $^{3}$Institute for Advanced Algorithms Research, Shanghai\par
  \endgroup
  \vskip 10pt
  \par\noindent\begin{minipage}{\textwidth}
\centering
\includegraphics[width=\textwidth,trim=22.5bp 0 22.5bp 0,clip]{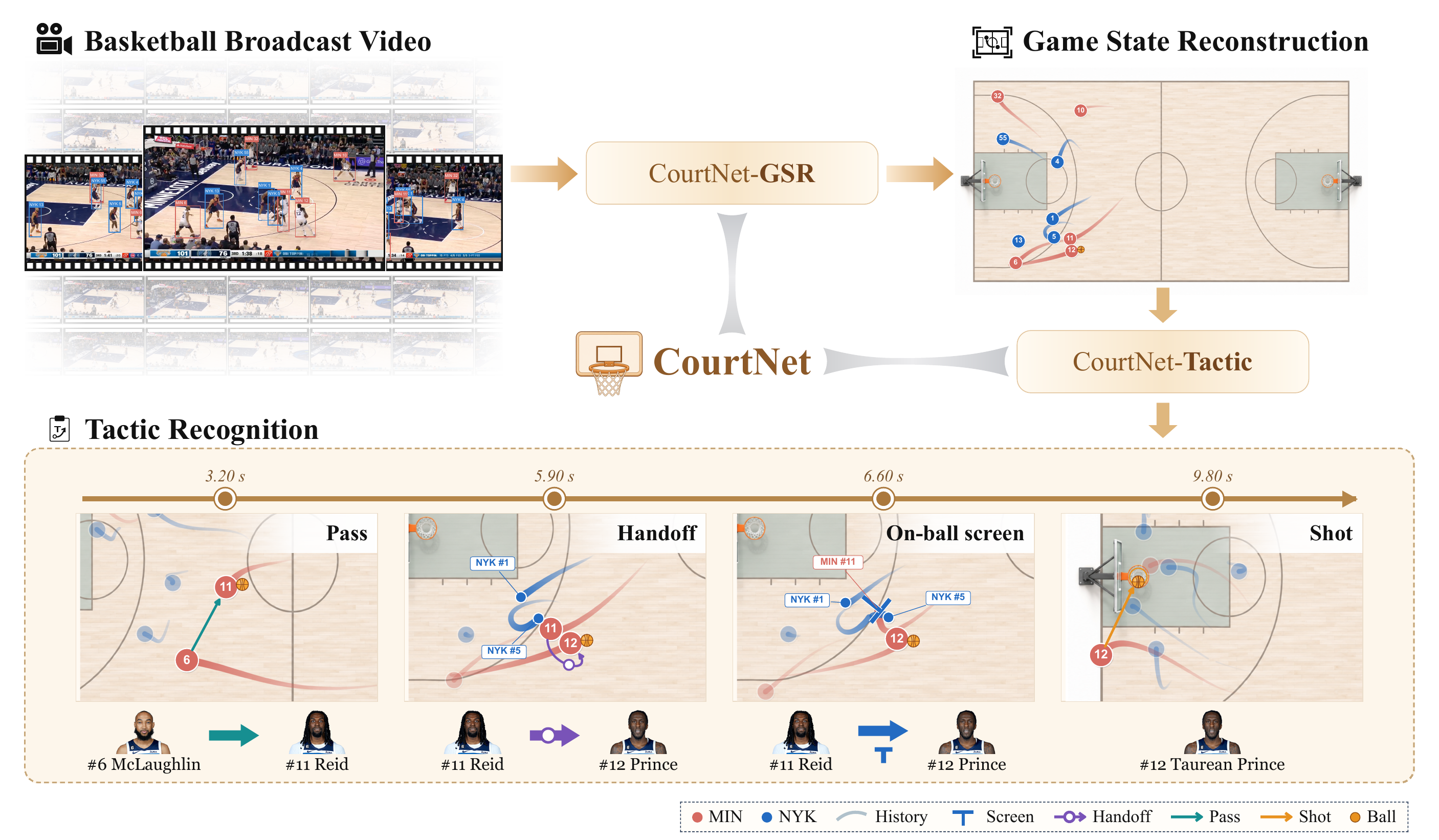}
\vspace{-20pt}
\captionof{figure}{\textbf{Basketball game state reconstruction and tactic recognition.} CourtNet estimates 2D player and 3D ball trajectories from broadcast video. A completion model fills gaps in these trajectories. CourtNet-Tactic uses the trajectories before completion to identify passes, handoffs, on-ball screens, shots, and the players involved.}
\label{fig:teaser}
\end{minipage}\par\vspace{6pt}
}

\makeatother
\input{Layout/fixed_floats}

\begin{document}
\maketitle
\BuildFixedFloatSchedule
\pdfbookmark[1]{Abstract}{abstract}
\begin{abstract}
Reconstructing player and ball trajectories from broadcast video provides a spatial representation of basketball games for motion analysis and tactical reasoning. Yet camera changes and occlusions leave incomplete observations of play. 
In this work, we study two tasks, basketball game state reconstruction (GSR) and tactic recognition, and introduce \mbox{\textbf{CourtBench}} to support their evaluation. Its GSR part pairs broadcast clips with player--ball trajectories across 98 games, while its tactical part assesses recognition of tactics from game states. We propose \mbox{\textbf{CourtNet}} to recover these states and analyze tactical interactions. \mbox{\textbf{CourtNet-GSR}} combines visual reconstruction and trajectory completion to estimate identity-consistent 2D player positions and 3D ball positions,
while \mbox{\textbf{CourtNet-Tactic}} uses the recovered trajectories for tactic recognition. For the GSR task, CourtNet-GSR achieves 66.1 GS-HOTA compared with 50.9 for previous baseline. On reconstructed trajectories, CourtNet-Tactic achieves micro-F1 scores of 61.9 for tactical event recognition.
Taken together, this work establishes a task-driven foundation for basketball tactical analysis from broadcast video and provides it with strong automatic pipelines.
\end{abstract}

\section{Introduction}
\label{sec:introduction}
Player movement and ball motion provide the spatial basis for understanding basketball games, from individual actions to coordinated team behavior. 
Recovering these trajectories from broadcast video would make spatial analysis possible without dedicated tracking cameras and support the study of spacing, movement, and tactical interactions. 
Prior work has investigated player tracking and calibration~\cite{hu2010robust}, 3D ball reconstruction~\cite{chen2009physics}, and in soccer, prior work has focused on game state reconstruction~\cite{somers2024soccernet} to retrieve trajectories from broadcast video. 
In  basketball broadcast, however, these trajectories must be recovered under frequent occlusions and camera changes, while preserving player identities and the ball's motion above the court. 
Also, players may leave the field of view, and camera cuts can interrupt observations of an ongoing play. 
As a result, a useful representation must therefore recover both visible states and missing trajectories to describe play.
\vspace{2pt}

In this work, we define two tasks for basketball broadcast analysis: (1) \textbf{Game state reconstruction (GSR)} recovers identity-consistent 2D player and 3D ball trajectories in a shared court coordinate system across camera views. Ball height captures motion beyond the court plane. (2) \textbf{Tactic recognition} identifies events and their participants from recovered states, including passes, handoffs, on-ball screens, and shots. To develop and evaluate these tasks, we introduce \mbox{\textbf{CourtBench}}. 
Its GSR dataset CourtBench-GSR pairs broadcast video with SportVU trajectories~\cite{linou_sportvu}, comprising 6,231 usable clips from 98 games with game-disjoint training, validation, and test sets. The benchmark measures spatial accuracy, identity consistency, and coverage across visible and missing views. 
Its tactic benchmark CourtBench-Tactic contains 392 plays from two additional NBA games, with 1,310 annotated events, and assesses tactic recognition and participant identification from recovered states.
\vspace{2pt}

We further propose \mbox{\textbf{CourtNet}} as a baseline for basketball game state reconstruction and trajectory-based tactical analysis. CourtNet-GSR reconstructs identity-consistent 2D player trajectories (X, Y) and 3D ball trajectories (X, Y, Z) using visual observations, temporal information, and player interactions. A separately trained conditional diffusion module completes missing positions while retaining observed coordinates and identities. CourtNet-Tactic uses the recovered trajectories to identify tactical events, their timing, and participating players. As shown in Figure~\ref{fig:teaser}, CourtNet transforms basketball broadcasts into game states and tactical event descriptions, supporting both trajectory reconstruction and tactic recognition.
\vspace{2pt}

On 541 held-out clips in CourtBench-GSR, CourtNet improves GS-HOTA from 50.9 to 66.1 over RF-DETR-H when the court is visible, using the same input player tracks. Completing missing trajectories raises GS-HOTA across entire clips from 61.6 to 62.5 and achieves 38.0 when the broadcast switches away from the court. Further comparisons examine motion priors, data augmentation, and model capacity. On CourtBench-Tactic, our rule-based branch achieves 61.9 micro-F1 for recognizing tactical events and 50.5 when correct participant identities are also required (Table~\ref{tab:tactic_recognition}), demonstrating the potential of reconstructed trajectories for tactical analysis and the remaining challenge of identifying who participates in each event.

To summarize, we make the following contributions in this paper: 
(i) we define basketball game state reconstruction and tactic recognition, and introduce \mbox{CourtBench} with a GSR dataset and benchmarks for evaluating game states and their use in tactical analysis; 
(ii) we propose \mbox{CourtNet}, with CourtNet-GSR reconstructing player and ball trajectories and CourtNet-Tactic identifying tactical events, their timing, and participants from these trajectories;
and (iii) we evaluate both tasks through player and ball reconstruction comparisons, trajectory completion ablations, and tactic recognition experiments, assessing spatial accuracy, identity consistency, recovery from missing observations, and event and participant recognition.

\section{Related Work}
\label{sec:related}

\noindent \textbf{Player and Ball Tracking in Broadcast Sports.} 
Occlusions, rapid motion, and camera cuts make tracking difficult in sports broadcasts~\cite{cui2023sportsmot,cioppa2022soccernettracking}. Prior work combines camera calibration with player tracking~\cite{hu2010robust} or uses learned identification to improve association~\cite{zhang2020multi,cui2023sportsmot}. DeepSportLab~\cite{ghasemzadeh2021deepsportlab} integrates ball detection, player segmentation, and pose estimation, while physics-based methods reconstruct 3D basketball trajectories~\cite{chen2009physics}. Fewer studies address player identification and 3D ball reconstruction jointly. We combine jersey-based association with spatiotemporal visual features for joint player and ball reconstruction.

\noindent \textbf{Sports Game State Reconstruction.}
GSR recovers athlete identities and spatial positions from broadcast video. SoccerNet-GSR~\cite{somers2024soccernet} formalized the task with GS-HOTA and an end-to-end baseline. Calibration and association methods improve localization under changing views~\cite{cioppa2021calibration,theiner2023tvcalib,golovkin2025broadcast,oo2026broadcast2pitch}. In basketball, BASKET~\cite{2025BASKET} studies fine-grained skill estimation at scale. Most GSR methods focus on 2D localization. We jointly recover 2D player trajectories with consistent identities and 3D ball trajectories, including during gaps in the broadcast view.

\noindent \textbf{Trajectory Modeling and Completion.}
Trajectory completion recovers missing observations using temporal context and agent interactions~\cite{du2023saits,tashiro2021csdi,choi2025midas}. Building on diffusion models~\cite{ho2020ddpm}, U2Diff~\cite{capellera2025unified} unifies forecasting and completion, while UniMTD~\cite{yang2025unified} uses masked diffusion for recovery. GenTac~\cite{rao2026gentac} incorporates tactical semantics into multi-player generation, and Min-SNR weighting~\cite{hang2023minsnr} improves diffusion training efficiency. Most studies of trajectory completion assume that agent identities and observed positions are already available. We integrate conditional completion into video-based GSR, where visual localization and identity association introduce errors into the observed trajectories.

\clearpage
\section{Task Specification}
\label{sec:task}

We study game state reconstruction (GSR) and tactic recognition from basketball broadcasts. Figure~\ref{fig:teaser} illustrates their inputs and outputs.

\suppressfloats[t]
\begin{table}[t]
\centering\small
\setlength{\tabcolsep}{3pt}\renewcommand{\arraystretch}{1.16}
\caption{\textbf{CourtBench-GSR dataset statistics.} Training, validation, and test games are disjoint.}
\vspace{-5pt}
\label{tab:dataset}
\begin{tabular*}{\linewidth}{@{\extracolsep{\fill}}lccc@{}}
\toprule[1.1pt]
\textbf{Split} & \textbf{\# Games} & \textbf{\# clips} & \textbf{\# Duration (hour)} \\
\midrule
Train & 79  & 5,091 & 24.03 \\
Validation & 10 & 599 & 2.815 \\
Test & 9 &  541 & 2.518\\
\midrule
\textbf{Total} & \textbf{98} & \textbf{6,231} &\textbf{29.37} \\
\bottomrule[1.1pt]
\vspace{-18pt}
\end{tabular*}
\end{table}

\begin{table}[t]
\centering\small
\caption{\textbf{CourtBench-Tactic evaluation statistics.} Per-category clip and event counts; a clip may contain multiple tactic types. Shot attempts are split by scoring range.}
\vspace{-5pt}
\label{tab:tactic_statistics}
\begin{tabular*}{\linewidth}{@{\extracolsep{\fill}}lcc@{}}
\toprule[1.1pt]
\textbf{Category} & \textbf{\# Clips} & \textbf{\# Events} \\
\midrule
On-ball screen & 127 & 139 \\
Hand-off &86 &94 \\
Pass & 315 & 709 \\
Two-point shot attempt & 177 &192 \\
Three-point shot attempt & 173 & 176 \\
\bottomrule[1.1pt]
\vspace{-23pt}
\end{tabular*}
\end{table}

\subsection{Basketball Game State Reconstruction}
\label{sec:task_gsr}

Given a monocular broadcast video represented by frames
$\mathcal{V} = \{I_t\}_{t=1}^{T}$, GSR produces frame-aligned trajectories for the players and the ball. The player output is
\[
\mathcal{P}
=
\left\{
\left(
\mathrm{id}_i,\,
\{(X_{i,t},Y_{i,t})\}_{t \in \mathcal{T}_i},\,
\mathrm{team}_i,\,
\mathrm{number}_i
\right)
\right\}_{i=1}^{N_p},
\]
where $\mathrm{id}_i$ is a temporally consistent predicted identity, $(X_{i,t},Y_{i,t})$ is the 2D court position of player $i$ at frame $t$, and $\mathrm{team}_i$ and $\mathrm{number}_i$ denote the player's team and jersey number when available. The ball output is
\[
\mathcal{B}
=
\{(X_t,Y_t,Z_t)\}_{t \in \mathcal{T}_b},
\]
where $(X_t,Y_t,Z_t)$ is the ball's 3D court position and $Z_t$ is its height above the court. All coordinates are expressed in meters and aligned with the input video frames. Positions or identity attributes may remain unknown, for example during occlusions or non-court views.

\subsection{Tactic Recognition}
\label{sec:task_tactic}

Given a broadcast video clip of a single basketball play, the tactic
recognition task is to predict a set of tactical events,
\[
\mathcal{E} = \{(c_j, [s_j, e_j], P_j)\}_{j=1}^{N_e},
\]
where \(N_e\) is the number of predicted events, \(c_j\) is the event
type, and \([s_j, e_j]\) gives the event's start and end times within
the clip. \(P_j\) maps each participant role for event \(j\) to a
predicted player identity (e.g., passer and receiver for a pass).
We consider four event types: pass, dribble handoff, on-ball screen,
and shot.

\section{Dataset and Benchmark}
\label{sec:courtbench}
\textbf{CourtBench} supports training and evaluation for basketball GSR (Section~\ref{sec:data_gsr}) and evaluation for tactic recognition (Section~\ref{sec:data_tactic}).

\subsection{Basketball Game State Reconstruction}
\label{sec:data_gsr}
CourtBench-GSR provides paired video and trajectory data. We split the data by game and evaluate reconstruction on held-out games.

\noindent \textbf{Data Source.}
We constructed our dataset by pairing NBA broadcast footage with SportVU tracking data~\cite{linou_sportvu}. The broadcasts provide the visual input for game state reconstruction, while SportVU provides ground-truth positions for the players and the ball. The available SportVU records cover 632 games from the 2015-2016 NBA season. We collected broadcast footage for 98 games, with a frame rate of 25 fps and a resolution of \(1280 \times 720\) pixels.

\par\vspace{10pt}
\noindent \textbf{Data Curation.}
We curate the data in two steps. The \textbf{Supplementary Materials} describe each step in detail.
\par\vspace{1pt}

\noindent\textit{(1) Temporal alignment.}
We align broadcast videos with SportVU trajectories using a coarse-to-fine procedure. We first sample videos at 2 fps and use PaddleOCR~\cite{ppocr2020} to read the game clock in the broadcast scorebug, matching these readings to SportVU records for an initial alignment. We then refine the temporal offset by comparing the motion of automatically associated players across the two sources while accounting for camera movement. We adjust the offset only when motion estimates consistently support the correction. Otherwise, we retain the initial alignment.
\vspace{4pt}

\noindent\textit{(2) Clip selection and quality control.}
We select offensive sequences in which the ball moves from one baseline across midcourt into the opposite half, using shot-clock resets as approximate endpoints. Without shot-clock data, we use ball movement toward the opposite basket. We check trajectory continuity, clock consistency, player counts, and temporal coverage, excluding clips with unreliable timestamp alignment, inconsistent camera and player motion, or valid camera coverage regions containing no SportVU players.
\vspace{5pt}

\noindent \textbf{Statistics and Evaluation.}
Table~\ref{tab:dataset} lists 6,231 usable clips from 98 games with game-disjoint training, validation, and test sets. To ensure reliable evaluation, we manually reviewed all 541 test samples to verify the temporal alignment between the videos and SportVU trajectories, as well as the accuracy of the non-court-view annotations. Metrics are defined in Section~\ref{sec:metrics}.
\clearpage
\subsection{Tactic Recognition}
\label{sec:data_tactic}
CourtBench-Tactic pairs broadcast clips of 392 NBA plays with annotations of tactical events and participant identities.

\medskip
\noindent\textbf{Data Source.}
CourtBench-Tactic is derived from PL-NBA~\cite{zhao2026plnba}, which provides complete NBA clips with event types, timestamps, player names, and textual descriptions, comprising all possession clips spanning two NBA games from the 2022-2023 season and is used exclusively for evaluation.

\medskip
\noindent\textbf{Data Curation.}
PL-NBA provides annotations for passes, shots and handoffs but lacks on-ball screen labels and participant roles. 
We therefore manually labeled them, including the participants for screens and handoffs, ball handler, screener or the giver and receiver, together with their respective defenders. For passes, we derive the passer and receiver identities from the existing annotations.

\medskip
\noindent\textbf{Statistics and Evaluation.}
The 392 plays span 81 minutes. Table~\ref{tab:tactic_statistics} summarizes 1,310 annotated events across four types of tactics. We report two-point and three-point shots separately. 
Since one possession can contain multiple tactic types, we evaluate event timing and participant identification using the protocol in Section~\ref{sec:metrics}.

\section{Method}
\label{sec:method}
\begin{figure*}[t]
\centering
\includegraphics[width=\textwidth]{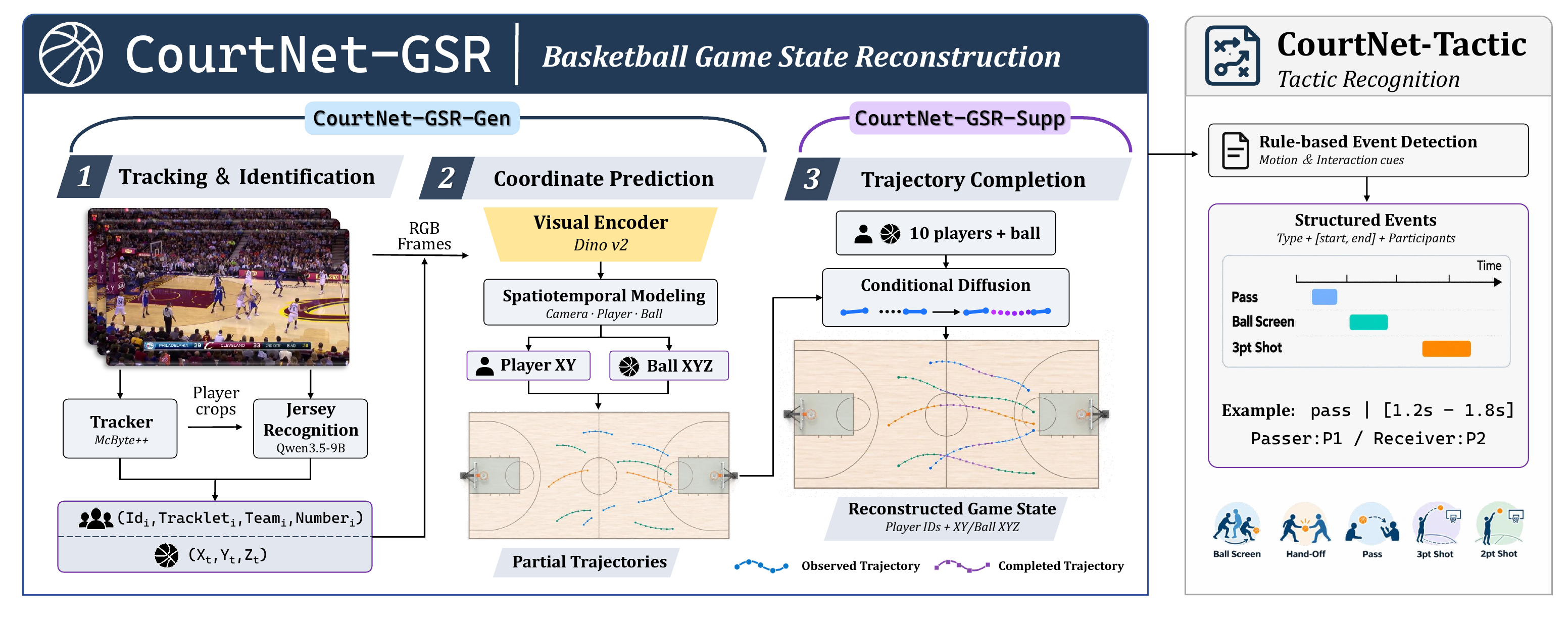}
\vspace{-25pt}
\caption{\textbf{CourtNet architecture.} CourtNet-GSR-Gen estimates 2D player and 3D ball coordinates from broadcast. CourtNet-GSR-Supp completes missing trajectories, and CourtNet-Tactic uses the reconstructed trajectories to recognize tactical events.}
\vspace{7.005pt}
\label{fig:architecture}
\end{figure*}

We propose \mbox{\textbf{CourtNet}} for basketball game state reconstruction and tactic recognition (Figure~\ref{fig:architecture}).

\subsection{Framework Overview}
\label{sec:formulation}

CourtNet-GSR-Gen maps video $\mathcal V$ to partial trajectories $(\widetilde{\mathcal P},\widetilde{\mathcal B})$ shared by two branches.
\begingroup
\predisplaypenalty=0
\setlength{\jot}{5pt}
\begin{equation}
\begin{aligned}
(\widetilde{\mathcal P},\widetilde{\mathcal B})
  &= F_{\mathrm{Gen}}(\mathcal V),\\
(\widehat{\mathcal P},\widehat{\mathcal B})
  &= F_{\mathrm{Supp}}(\widetilde{\mathcal P},\widetilde{\mathcal B}),\\
\widehat{\mathcal E}
  &= F_{\mathrm{Tactic}}(\widetilde{\mathcal P},\widetilde{\mathcal B}).
\end{aligned}
\label{eq:joint_task}
\end{equation}
\endgroup
CourtNet-GSR-Supp fills gaps in eligible trajectories and preserves observed positions. CourtNet-Tactic applies fixed rules directly to the partial trajectories to predict events $\widehat{\mathcal E}$ and their participants.

\medskip
\subsection{Architecture}
\label{sec:architecture}

\subsubsection{CourtNet-GSR}
\label{sec:courtnet_gsr}
\paragraph{CourtNet-GSR-Gen} estimates 2D player and 3D ball positions from broadcast frames and associated tracks in five steps.

\vspace{11pt}
\noindent\textit{(1) Tracking and identity association.}
We track players with McByte++~\cite{stanczyk2026mcbyteplusplus} and the ball with detections from RF-DETR~\cite{robinson2026rfdetr}. Qwen3.5-9B~\cite{qwen2026qwen35} reads jersey colors and numbers to help associate player tracklets.

\vspace{11pt}
\noindent\textit{(2) Shared visual encoding.}
A DINOv2 encoder initialized with RF-DETR weights~\cite{robinson2026rfdetr,oquab2023dinov2} extracts a feature map for frame $I_t$. Spatial pooling yields scene features $\mathbf G_t$. Tracked boxes define the regions from which we extract player and ball features $\mathbf R^p_t$ and $\mathbf R^b_t$.

\vspace{11pt}
\noindent\textit{(3) Camera context modeling.}
The camera module combines scene features $\mathbf G_t$ across frames using their timestamps. It estimates camera context $\mathbf C_t$ for player and ball localization and an image-to-court mapping $H_t$ for projecting player positions.

\vspace{11pt}
\noindent\textit{(4) Player localization.}
The player module combines local features $\mathbf R^p_t$ and tracked boxes
with scene features $\mathbf G_t$, camera context $\mathbf C_t$, and temporal
information along each track. Interactions among players further enrich
the resulting features $\mathbf P_t$, which guide geometric projection
through $H_t$ and learned corrections to estimate 2D court positions.

\noindent\textit{(5) Ball localization.}
The ball module combines local features $\mathbf R^b_t$ and available boxes
with scene, camera, and player context $(\mathbf G_t,\mathbf C_t,\mathbf P_t)$
and temporal information to predict 3D ball positions. This context helps localize the ball in court views even when the detector misses it.

We jointly train the visual encoder and the camera, player, and ball modules using six losses for position ($\mathcal{L}_{\mathrm{pos}}$), motion ($\mathcal{L}_{\mathrm{motion}}$), reference point ($\mathcal{L}_{\mathrm{anchor}}$), residual ($\mathcal{L}_{\mathrm{res}}$), uncertainty ($\mathcal{L}_{\mathrm{unc}}$), and observation ($\mathcal{L}_{\mathrm{vis}}$). These losses supervise position and motion, regularize player geometry, and train auxiliary uncertainty and visibility heads. Section~\ref{app:gen_losses} gives their definitions and weights.

\paragraph{CourtNet-GSR-Supp} uses conditional diffusion~\cite{ho2020ddpm,tashiro2021csdi} to fill gaps in the trajectories predicted by CourtNet-GSR-Gen. These gaps can arise from occlusions, lost tracks, or camera cuts.

\noindent\textit{(1) Conditioning.}
The model conditions on observed coordinates, masks, timestamps, and entity types. A motion prior linearly interpolates between observations and extrapolates at sequence boundaries using velocities estimated from up to five adjacent observed frames. Each denoising step updates only missing positions and preserves the observed coordinates.

\noindent\textit{(2) Two-stage training.}
We first pretrain the model on SportVU trajectories~\cite{linou_sportvu} using temporal crops, within-team player permutations, and synthetic visibility gaps. This procedure yields over seven times as many examples per epoch as training on CourtBench-GSR. We then fine-tune the model on CourtBench-GSR using visibility masks from the broadcasts. Section~\ref{app:augmentation} details the augmentations and sampling ratios.

\subsubsection{CourtNet-Tactic}
\label{sec:courtnet_tactic}

CourtNet-Tactic uses the partial trajectories from CourtNet-GSR-Gen, timestamps, and predicted player and team identities. Its rules determine event types, time intervals, and participant roles.
\begin{itemize}
  \setlength{\itemsep}{1pt}
  \setlength{\parskip}{0pt}
  \item \textbf{Two-point shots.} Detect the ball rising from a recent ball handler and traveling toward the basket, with the shooter in the two-point region at release.
  \item \textbf{Three-point shots.} Apply the same criteria when the shooter releases the ball from beyond the three-point line.
  \item \textbf{On-ball screens.} Identify a teammate near both the ball handler and a defender as the handler moves close to the teammate and retains possession.
  \item \textbf{Handoffs.} Detect a stable transfer of control between nearby teammates when the ball stays low and the receiver subsequently moves.
  \item \textbf{Passes.} Use ball displacement and speed to detect stable transfers of control between teammates. Exclude handoffs and rebounds following shots.
\end{itemize}

\section{Experiments}
\label{sec:experiments}
We evaluate visual reconstruction, trajectory completion, and tactic recognition (Sections~\ref{sec:implementation_pointer}--\ref{sec:performance_tactic}), then ablate both stages of CourtNet-GSR (Section~\ref{sec:ablations}).

\subsection{Experimental Setup}
\label{sec:implementation_pointer}

\paragraph{Evaluation setting.}
We evaluate GSR on all 541 test clips from nine held-out games, including non-court views and clips ineligible for completion. The offline pipeline uses supplied shot and court-view labels, manually confirmed team colors, and observations before and after gaps. We never use test scores to select or retrain models.
Court views show wide-angle play, although players or the ball may be occluded or outside the frame. Neither visual method outputs coordinates during non-court views, such as close-ups. We evaluate tactic recognition separately on CourtBench-Tactic.

\paragraph{RF-DETR-H baseline.}
RF-DETR-H uses a fixed pretrained RF-DETR court keypoint
detector~\cite{roboflow2026basketballcourt22} to estimate per-frame
homographies and project the bottom center of each player box onto the court. Both methods use the same boxes, predicted identities, and jersey attributes to isolate the effect of coordinate prediction. RF-DETR-H provides no 3D ball estimates.

\paragraph{Completion settings.}
We compare no completion, interpolation with endpoint
extrapolation, and CourtNet-GSR-Supp Base (B) and Large (L).
For each coordinate method, all completion variants use the same player slots, masks, and eligibility criteria. We score skipped clips as well.
For RF-DETR-H, learned completion receives ground-truth (GT) ball
coordinates throughout the timeline as privileged context,
whereas CourtNet uses predicted ball coordinates.
The assisted ball input is not scored as a prediction.
Implementation details and completion counts are provided in
the \textbf{Supplementary Materials}.

\paragraph{Metrics.}
\label{sec:metrics}
\noindent\textit{(1) GSR.}
\label{sec:metrics_gsr}
XY-HOTA measures spatial tracking. GS-HOTA and GS-IDF1 additionally require correct team and jersey attributes~\cite{somers2024soccernet}. We use a distance-based similarity with scale $\tau=2$\,m.
Player position errors use spatial matching without identity
or distance gating, while ball errors measure 3D distance.
These errors are conditional on matched player predictions or
available ball outputs and are reported alongside coverage and
SR@$r$, the fraction of valid GT targets recovered within
$r$ meters.
Missing predictions count against tracking, coverage, and
success rates.

\smallskip
\noindent\textit{(2) Tactic recognition.}
\label{sec:metrics_tactic}
We report micro-F1 using one-to-one matching within each clip
and event class, requiring both temporal boundaries to be within
1\,s. Event-only matching ignores identities; identity-aware
matching additionally requires all participant roles to match
and excludes GT events with unresolved identities.

\smallskip
\noindent\textit{(3) Completion model analysis.}
On hidden valid positions, we report sample-averaged displacement
error (avgADE@$K$), the lowest error among samples for each
entity and window (oracle minADE@$K$),
and continuous ranked probability score (CRPS).
We use $K=20$ for diffusion models and $K=1$ for deterministic
methods. We select checkpoints on validation data and score
hidden positions in held-out games (Section~\ref{app:completion_metrics}).

\subsection{CourtNet-GSR-Gen}
\label{sec:benchmark_performance}
\label{sec:performance_gsr}
\begin{table}[t]
\centering
\caption{\textbf{Player reconstruction on court-view frames.} Both methods share tracks and identity attributes, without completion. Errors use matched predictions. Best results are \textbf{bold}.}
\vspace{-5pt}
\label{tab:visual_reconstruction}
\footnotesize
\setlength{\tabcolsep}{2pt}\renewcommand{\arraystretch}{1.16}
\begin{tabular*}{\linewidth}{@{\extracolsep{\fill}}lccccc@{}}
\toprule
& \multicolumn{2}{c}{\textbf{Tracking} $\uparrow$} & \textbf{Coverage} $\uparrow$ & \multicolumn{2}{c}{\textbf{Error (m)} $\downarrow$} \\
\cmidrule(lr){2-3}\cmidrule(lr){5-6}
\textbf{Method} & XY-HOTA & GS-HOTA & (\%) & Mean & RMSE \\
\midrule
RF-DETR-H & 57.348 & 50.885 & 80.166 & 0.6168 & 6.4362 \\
Ours (Gen) & \textbf{74.391} & \textbf{66.103} & \textbf{80.348} & \textbf{0.3068} & \textbf{0.4963} \\
\bottomrule
\end{tabular*}
\end{table}

\paragraph{More accurate player localization under shared inputs.}
Table~\ref{tab:visual_reconstruction} shows that CourtNet-GSR-Gen raises court-view GS-HOTA from 50.89 to 66.10 and XY-HOTA from 57.35 to 74.39 over RF-DETR-H. Mean player error falls from 0.617 to 0.307\,m, a reduction of about 50\%, at nearly identical matching coverage. CourtNet-GSR-Gen also predicts a 3D ball position for every valid court-view annotation, with a mean error of 0.613\,m and an SR@1\,m of 87.50\%. RF-DETR-H provides no ball estimates.

\paragraph{Robustness to large localization errors.}
RF-DETR-H has a median player error of 0.46\,m and a 90th-percentile error of 1.12\,m (Table~\ref{tab:court_position}). Occasional large errors raise its RMSE to 6.44\,m. CourtNet-GSR-Gen reduces RMSE to 0.50\,m, approximately one-thirteenth of the baseline value.

\subsection{CourtNet-GSR-Supp}
\label{sec:missing_observations}
When players leave and re-enter the view, tracking errors can fragment their trajectories or associate different players, leaving completion with a missing endpoint or mismatched endpoints. We therefore evaluate both predicted tracks on the full test set and human-curated ``golden'' tracks on a diagnostic subset to assess completion with more reliable identity associations.
\begin{table}[t]
\centering
\caption{\textbf{Player recovery over all frames and non-court views.} Supp denotes CourtNet-GSR-Supp. $^{\dagger}$GT ball conditioning; CourtNet uses predicted ball coordinates. Best scores ($\uparrow$) within each coordinate model are \textbf{bold}. Dashes indicate no predictions.}
\vspace{-5pt}
\label{tab:missing_view_reconstruction}
\footnotesize
\setlength{\tabcolsep}{2pt}\renewcommand{\arraystretch}{1.16}
\begin{tabular*}{\linewidth}{@{\extracolsep{\fill}}lcccc@{}}
\toprule
& \multicolumn{2}{c}{\textbf{All frames}} & \multicolumn{2}{c}{\textbf{Non-court-view}} \\
\cmidrule(lr){2-3}\cmidrule(lr){4-5}
\textbf{Completion} & GS-HOTA & GS-IDF1 & GS-HOTA & GS-IDF1 \\
\midrule
\multicolumn{5}{c}{CourtNet-GSR-Gen coordinates} \\
\midrule
None & 61.583 & \textbf{70.114} & -- & -- \\
Interpolation & 59.861 & 67.474 & 26.156 & 24.070 \\
Supp (B) & 62.255 & 69.507 & 37.454 & 38.094 \\
Supp (L) & \textbf{62.472} & 69.660 & \textbf{38.031} & \textbf{38.117} \\
\midrule
\multicolumn{5}{c}{RF-DETR-H coordinates} \\
\midrule
None & \textbf{47.530} & \textbf{60.837} & -- & -- \\
Interpolation & 45.405 & 57.329 & 21.915 & 17.848 \\
Supp (B)$^{\dagger}$ & 46.009 & 57.933 & \textbf{26.100} & \textbf{22.987} \\
Supp (L)$^{\dagger}$ & 46.038 & 57.997 & 25.940 & 22.731 \\
\bottomrule
\end{tabular*}
\end{table}

\begin{table}[t]
\centering\footnotesize
\setlength{\tabcolsep}{1pt}\renewcommand{\arraystretch}{1.16}
\caption{\textbf{Player tracking with human-curated tracks.} $^{\dagger}$GT ball conditioning; CourtNet uses predicted ball positions. Best/second-best scores ($\uparrow$) within each block are \textbf{bold}/\underline{underlined}.}
\vspace{-5pt}
\label{tab:all_frames_golden_tracker}
\begin{tabular*}{\linewidth}{@{\extracolsep{\fill}}lcccc@{}}
\toprule[1.1pt]
\textbf{Completion} & \textbf{XY-HOTA} & \textbf{GS-HOTA} & \textbf{XY-IDF1} & \textbf{GS-IDF1} \\
\midrule
\multicolumn{5}{c}{\textit{Our coordinate model}} \\
\midrule[0.35pt]
None & 74.514 & 65.667 & 86.855 & 74.395 \\
Interpolation & 74.451 & 65.495 & 85.831 & 73.411 \\
CourtNet-GSR-Supp (B) & \underline{78.554} & \underline{68.979} & \underline{89.001} & \underline{76.210} \\
CourtNet-GSR-Supp (L) & \textbf{79.298} & \textbf{69.563} & \textbf{89.521} & \textbf{76.674} \\
\midrule
\multicolumn{5}{c}{\textit{RF-DETR-H}} \\
\midrule[0.35pt]
None & \textbf{57.732} & \textbf{50.888} & \textbf{76.027} & \textbf{64.940} \\
Interpolation & 56.810 & 50.190 & 73.634 & 63.015 \\
CourtNet-GSR-Supp (B)$^{\dagger}$ & \underline{57.441} & \underline{50.627} & \underline{74.294} & 63.491 \\
CourtNet-GSR-Supp (L)$^{\dagger}$ & 57.280 & 50.529 & 74.289 & \underline{63.560} \\
\bottomrule[1.1pt]
\end{tabular*}
\end{table}

\paragraph{CourtNet-GSR-Supp improves missing-view recovery.}
On non-court-view frames, Supp (L) achieves 38.03 GS-HOTA versus 26.16 for interpolation, a gain of 11.88 points (Table~\ref{tab:missing_view_reconstruction}). The full-timeline gain over no completion is smaller: 61.58 to 62.47, while interpolation lowers the score to 59.86. GS-IDF1 also decreases from 70.11 to 69.66 with Supp (L). Thus, recovering missing positions improves tracking quality in aggregate but does not ensure better identity consistency. With RF-DETR-H coordinates and GT ball input, Supp also outperforms interpolation on non-court views but scores below the baseline without completion on the full timeline.

\paragraph{Completion benefits with human-curated tracks.}
Table~\ref{tab:all_frames_golden_tracker} evaluates 45 manually curated clips from nine games, with five clips per game and ten player identities per clip. Manual curation is limited to reconnecting fragmented tracks, without removing any observations. Human-curated tracks and team groups are fixed as inputs of CourtNet-GSR-Supp; Qwen-predicted team and jersey attributes are retained for identity evaluation. With CourtNet coordinates, Supp (L) raises GS-HOTA from 65.67 to 69.56 and GS-IDF1 from 74.40 to 76.67, gains of 3.90 and 2.28 points. Both Base and Large improve all four tracking metrics over no completion, whereas interpolation does not. This comparison demonstrates that CourtNet-GSR-Supp can improve spatial tracking and identity-aware scores together, beyond simply increasing the number of available positions.

These gains demonstrate the benefit of completion with curated player associations, while full-pipeline scores also reflect failures in constructing its conditioning trajectories. 

\vspace{-6pt}
\paragraph{Ball recovery improves accuracy at equal coverage.}
\begin{table}[t]
\centering
\caption{\textbf{3D ball recovery with trajectory completion.} Mean error (m) is conditional on available predictions; coverage and SR@1\,m are percentages. Bold marks the best error among equal-coverage completion methods and the highest SR in each subset.}
\vspace{-5pt}
\label{tab:ball}
\footnotesize
\setlength{\tabcolsep}{3pt}\renewcommand{\arraystretch}{1.16}
\begin{tabular*}{\linewidth}{@{\extracolsep{\fill}}lccc@{}}
\toprule
\textbf{Completion} & \textbf{Coverage} $\uparrow$ & \textbf{Mean} $\downarrow$ & \textbf{SR@1\,m} $\uparrow$ \\
\midrule
\multicolumn{4}{c}{\textbf{All frames}} \\
\midrule
None & 92.044 & 0.6130 & 80.542 \\
Interpolation & 99.624 & 0.7439 & 82.312 \\
Supp (B) & 99.624 & \textbf{0.7046} & \textbf{83.379} \\
Supp (L) & 99.624 & 0.7082 & 83.313 \\
\midrule
\multicolumn{4}{c}{\textbf{Non-court-view frames}} \\
\midrule
None & 0 & -- & 0 \\
Interpolation & 95.270 & 2.3333 & 22.251 \\
Supp (B) & 95.270 & \textbf{1.8168} & \textbf{35.661} \\
Supp (L) & 95.270 & 1.8647 & 34.832 \\
\bottomrule
\end{tabular*}
\end{table}

All completion methods raise temporal ball coverage from 92.04\% to 99.62\% (Table~\ref{tab:ball}). At this shared coverage, CourtNet-GSR-Supp improves on interpolation: Supp (B) reduces non-court-view mean error from 2.33 to 1.82\,m and raises SR@1\,m from 22.25\% to 35.66\%; Supp (L) achieves 1.86\,m and 34.83\%. Supp (B) is slightly better on these ball metrics, while Supp (L) is better on player tracking. 

\vspace{-6pt}
\paragraph{Qualitative recovery.}
\begin{figure*}[t]
\centering
\includegraphics[width=\textwidth]{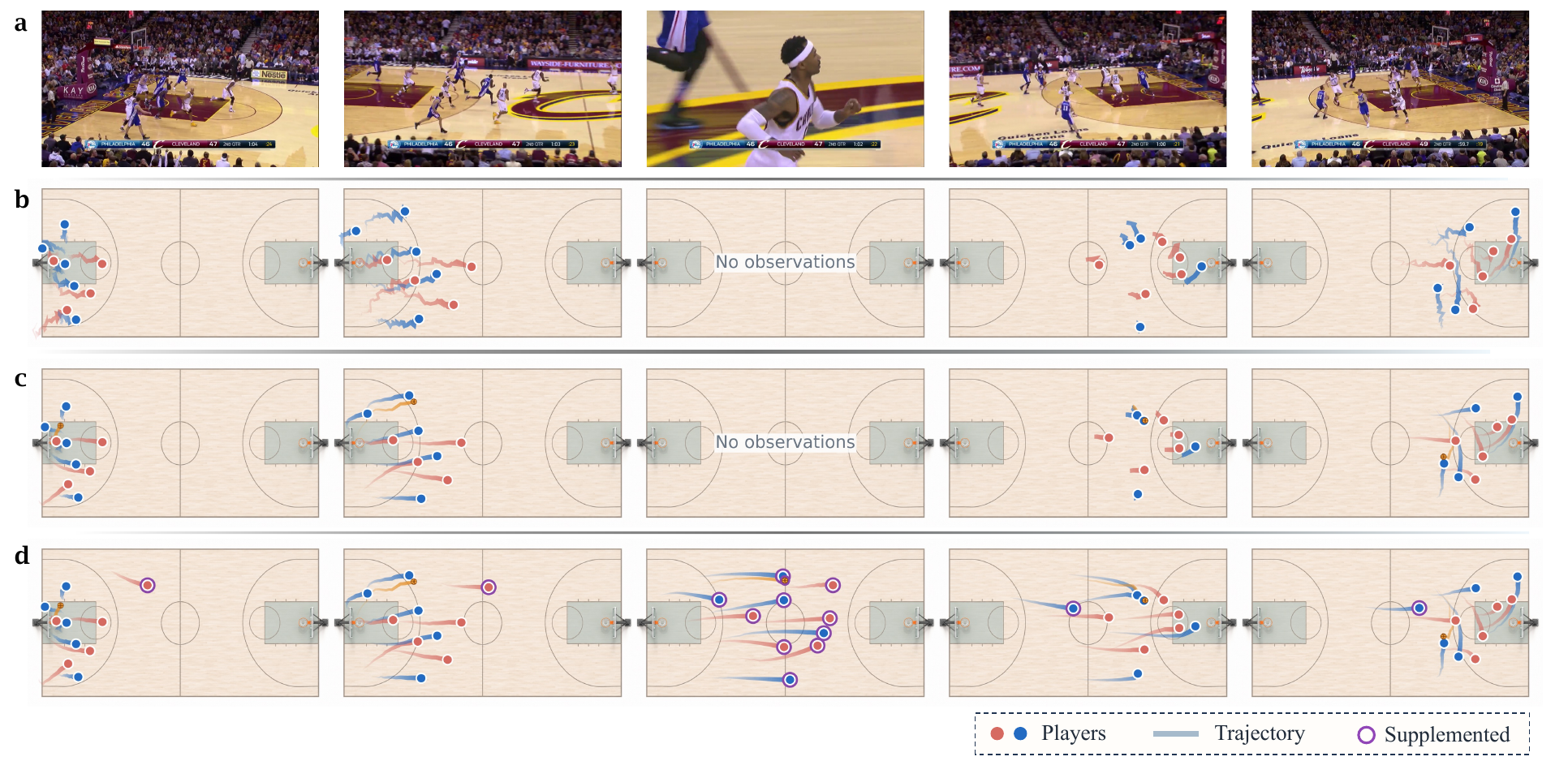}
\vspace{-15pt}
\caption{\textbf{Qualitative results of basketball game state reconstruction.} (a) Original broadcast frames. (b) Player trajectories from RF-DETR-H. (c) Player and ball trajectories predicted by CourtNet-GSR-Gen. (d) Final trajectories after completion with CourtNet-GSR-Supp. Columns show successive moments from the same sequence.}
\label{fig:gsr_qualitative}
\end{figure*}

Figure~\ref{fig:gsr_qualitative} illustrates the two reconstruction stages during camera motion and a close-up cut. Gen yields smoother trajectories than RF-DETR-H in the visible court sequence; Supp fills both the close-up interval and missing player segments within court views.

\subsection{Tactic Recognition from Reconstructed States}
\label{sec:performance_tactic}
\begin{table}[t]
\centering
\caption{\textbf{Tactic recognition on CourtBench-Tactic.} We report F1 scores (\%, $\uparrow$) using CourtNet-GSR-Gen trajectories without completion. Identity-aware evaluation additionally requires correct participant roles. Full precision and recall appear in Table~\ref{tab:tactic_recognition_full}.}
\vspace{-5pt}
\label{tab:tactic_recognition}
\small
\setlength{\tabcolsep}{3pt}\renewcommand{\arraystretch}{1.16}
\begin{tabular*}{\linewidth}{@{\extracolsep{\fill}}lcc@{}}
\toprule
\textbf{Event} & \textbf{Event-only} & \textbf{Identity-aware} \\
\midrule
On-ball screen & 55.90 & 37.27 \\
Hand-off & 57.14 & 36.02 \\
Pass & 67.63 & 58.08 \\
2-point shot & 52.07 & 42.98 \\
3-point shot & 62.86 & 53.51 \\
\midrule
Micro-average & \textbf{61.92} & \textbf{50.47} \\
\bottomrule
\end{tabular*}
\end{table}

We evaluate CourtNet-Tactic using player and ball trajectories predicted by CourtNet-GSR-Gen, without trajectory completion. RF-DETR-H does not estimate ball trajectories and therefore cannot supply the inputs required by the same recognition rules. CourtNet-Tactic achieves an event-only micro-F1 of 61.92 and an identity-aware micro-F1 of 50.47 (Table~\ref{tab:tactic_recognition}). Passes have the highest F1 under both protocols; screens and handoffs yield lower identity-aware F1, at 37.27 and 36.02. These results demonstrate the use of reconstructed states for event and participant recognition. 

\subsection{Ablation Studies}
\label{sec:ablations}
\begin{table*}[!t]
\centering
\caption{\textbf{Trajectory completion comparisons and ablations.} We mask SportVU trajectories according to broadcast visibility and evaluate all methods on the same masked player and ball positions across 546 test windows from nine games. B and L denote Base and Large. Bold marks the lowest error (m, $\downarrow$) in each column at the precision shown.}
\label{tab:gsrsupp_ablation}
\small
\setlength{\tabcolsep}{2pt}
\renewcommand{\arraystretch}{1.08}
\begin{tabular*}{\linewidth}{@{\extracolsep{\fill}}lccccccccccc@{}}
\toprule
\multirow{2}{*}{Method} & \multirow{2}{*}{Prior} & \multirow{2}{*}{Pretrain} & \multicolumn{3}{c}{Player XY} & \multicolumn{3}{c}{Ball XYZ} & \multicolumn{3}{c}{Overall}\\
\cmidrule(lr){4-6}\cmidrule(lr){7-9}\cmidrule(l){10-12}
 & & & avgADE & minADE & CRPS & avgADE & minADE & CRPS & avgADE & minADE & CRPS\\
\midrule
Interpolation & -- & -- & 1.210 & 1.210 & 0.747 & 1.118 & 1.118 & 0.529 & 1.201 & 1.201 & 0.727\\
Direct regression & \cbcheck & \cbcross & 0.793 & 0.793 & 0.497 & 1.017 & 1.017 & 0.486 & 0.813 & 0.813 & 0.496\\
SAITS~\cite{du2023saits} & \cbcheck & \cbcross & 0.988 & 0.988 & 0.617 & 1.104 & 1.104 & 0.519 & 0.999 & 0.999 & 0.609\\
CSDI~\cite{tashiro2021csdi} & \cbcheck & \cbcross & 1.158 & 0.503 & 0.417 & 1.281 & 0.758 & 0.367 & 1.170 & 0.526 & 0.413\\
\midrule
Supp (B) & \cbcross & \cbcross & 0.881 & \textbf{0.402} & 0.338 & 1.131 & 0.776 & 0.399 & 0.903 & 0.436 & 0.344\\
Supp (B) & \cbcheck & \cbcross & 0.729 & 0.437 & 0.345 & 0.935 & 0.702 & 0.364 & 0.747 & 0.461 & 0.347\\
Supp (B) & \cbcheck & \cbcheck & 0.564 & 0.425 & \textbf{0.301} & 0.635 & \textbf{0.528} & \textbf{0.255} & 0.571 & \textbf{0.434} & \textbf{0.297}\\
Supp (L) & \cbcheck & \cbcheck & \textbf{0.530} & 0.450 & \textbf{0.301} & \textbf{0.614} & 0.541 & 0.257 & \textbf{0.537} & 0.458 & \textbf{0.297}\\
\bottomrule
\end{tabular*}
\end{table*}

\paragraph{CourtNet-GSR-Supp.}
We mask ground-truth SportVU trajectories according to broadcast visibility to isolate completion from upstream errors (Table~\ref{tab:gsrsupp_ablation}). Direct regression achieves an overall \mbox{avgADE} of 0.813\,m, the lowest among the four baselines.

The motion prior can draw on observations outside the window. For Base trained from scratch, it lowers overall avgADE from 0.903 to 0.747\,m but raises oracle minADE from 0.436 to 0.461\,m. Pretraining on augmented SportVU trajectories lowers Base avgADE to 0.571\,m. Pretrained Large achieves the lowest avgADE (0.537\,m) and pretrained Base the lowest minADE (0.434\,m). We extended training for CSDI and Base without the prior, but training times still vary across models (Section~\ref{app:completion_test_ablation}).

\setcounter{table}{8}
\par\medskip\noindent
\begin{minipage}{\linewidth}
\centering
\captionof{table}{\textbf{Effect of temporal and player context on 3D ball localization.} We evaluate CourtNet-GSR-Gen before trajectory completion on valid court-view frames sampled at 12.5\,Hz from 541 test clips. We group frames by whether the ball detector returns a box and report mean 3D error (m) and SR@1\,m (\%). All variants use the same training seed and achieve 100\% coverage.}
\label{tab:gen_ball_context}
\footnotesize
\setlength{\tabcolsep}{2pt}
\renewcommand{\arraystretch}{1.12}
\begin{tabular*}{\linewidth}{@{\extracolsep{\fill}}lccc@{}}
\toprule
 & Box present & \multicolumn{2}{c}{Box missing}\\
 & ($n=88{,}365$) & \multicolumn{2}{c}{($n=15{,}990$)}\\
\cmidrule(lr){2-2}\cmidrule(l){3-4}
Configuration & Error $\downarrow$ & Error $\downarrow$ & SR@1\,m $\uparrow$\\
\midrule
Full model & \textbf{0.549} & \textbf{0.902} & \textbf{73.78}\\
No cross-frame attention & 0.670 & 1.477 & 56.74\\
No player tokens for ball & 0.573 & 0.965 & 70.32\\
\bottomrule
\end{tabular*}
\end{minipage}
\par

\paragraph{CourtNet-GSR-Gen.}
Temporal context helps most when the ball box is missing (Table~\ref{tab:gen_ball_context}). Restricting temporal attention to the current frame in the camera, player, and ball branches raises mean 3D error by 0.576\,m without a box and 0.121\,m with one. Removing player tokens from the ball branch's cross-attention while retaining scene and camera tokens raises error by 0.063\,m and lowers SR@1\,m by 3.46 percentage points on missing-box samples. Both ablations increase error on these samples in all nine games.

\section{Conclusion}
\label{sec:conclusion}
We introduced CourtBench and CourtNet to study basketball game state reconstruction and tactic recognition from broadcast video. CourtNet improves player localization in court views, and offline completion recovers missing positions during gaps in coverage. The partial trajectories also support rule-based recognition of tactical events. Identifying the players involved in each event and completing trajectories when observations are noisy remain open challenges.

\FloatBarrier
\RestoreNormalFloatInputs
\clearpage
\pdfbookmark[1]{LLM Usage Statement}{llm-usage}
\section*{LLM Usage Statement}
We primarily used OpenAI Codex to conduct literature searches for related work and assist with code development. In preparing the manuscript, we used it to polish and streamline the language and to identify typographical and grammatical errors. Qwen3.5-9B was used in this work for jersey color recognition and jersey number recognition.

\pdfbookmark[1]{References}{references}
{\small
\bibliographystyle{ieeenat_fullname}
\bibliography{main}

@article{du2023saits,
 author={Du, Wenjie and Cote, David and Liu, Yan},
 title={{SAITS}: Self-Attention-based Imputation for Time Series},
 journal={Expert Systems with Applications}, volume={219}, pages={119619}, year={2023},
 doi={10.1016/j.eswa.2023.119619}
}

@inproceedings{2025BASKET,
  title={{BASKET}: A Large-Scale Video Dataset for Fine-Grained Skill Estimation},
  author={ Pan, Yulu  and  Zhang, Ce  and  Bertasius, Gedas },
  booktitle={Proceedings of the IEEE/CVF Conference on Computer Vision and Pattern Recognition (CVPR)},
  pages={28952--28962},
  doi={10.1109/CVPR52734.2025.02696},
  year={2025},
}

@inproceedings{cui2023sportsmot,
  title={Sportsmot: A large multi-object tracking dataset in multiple sports scenes},
  author={Cui, Yutao and Zeng, Chenkai and Zhao, Xiaoyu and Yang, Yichun and Wu, Gangshan and Wang, Limin},
  booktitle={2023 IEEE/CVF International Conference on Computer Vision (ICCV)},
  pages={9887--9897},
  year={2023},
  organization={IEEE}
}

@inproceedings{cioppa2022soccernettracking,
  title={Soccernet-tracking: Multiple object tracking dataset and benchmark in soccer videos},
  author={Cioppa, Anthony and Giancola, Silvio and Deliege, Adrien and Kang, Le and Zhou, Xin and Cheng, Zhiyu and Ghanem, Bernard and Van Droogenbroeck, Marc},
  booktitle={2022 IEEE/CVF Conference on Computer Vision and Pattern Recognition Workshops (CVPRW)},
  pages={3490--3501},
  year={2022},
  organization={IEEE}
}

@inproceedings{theiner2023tvcalib,
  title={Tvcalib: Camera calibration for sports field registration in soccer},
  author={Theiner, Jonas and Ewerth, Ralph},
  booktitle={2023 IEEE/CVF Winter Conference on Applications of Computer Vision (WACV)},
  pages={1166--1175},
  year={2023},
  organization={IEEE}
}

@inproceedings{choi2025midas,
  title={Trajectory imputation in multi-agent sports with derivative-accumulating self-ensemble},
  author={Choi, Han-Jun and Kim, Hyunsung and Lee, Minho and Jeong, Minchul and Kim, Changjo and Yoon, Jinsung and Ko, Sang-Ki},
  booktitle={Joint European Conference on Machine Learning and Knowledge Discovery in Databases},
  pages={336--353},
  year={2025},
  organization={Springer}
}

@inproceedings{cioppa2021calibration,
  title={Camera calibration and player localization in soccernet-v2 and investigation of their representations for action spotting},
  author={Cioppa, Anthony and Deliege, Adrien and Magera, Floriane and Giancola, Silvio and Barnich, Olivier and Ghanem, Bernard and Van Droogenbroeck, Marc},
  booktitle={2021 IEEE/CVF Conference on Computer Vision and Pattern Recognition Workshops (CVPRW)},
  pages={4532--4541},
  year={2021},
  organization={IEEE}
}

@inproceedings{tashiro2021csdi,
 author={Tashiro, Yusuke and Song, Jiaming and Song, Yang and Ermon, Stefano},
 title={{CSDI}: Conditional Score-based Diffusion Models for Probabilistic Time Series Imputation},
 booktitle={Advances in Neural Information Processing Systems}, volume={34}, year={2021}
}

@inproceedings{ho2020ddpm,
 author={Ho, Jonathan and Jain, Ajay and Abbeel, Pieter},
 title={Denoising Diffusion Probabilistic Models},
 booktitle={Advances in Neural Information Processing Systems}, volume={33}, year={2020}
}

@inproceedings{hang2023minsnr,
 author={Hang, Tiankai and Gu, Shuyang and Li, Chen and Bao, Jianmin and Chen, Dong and Hu, Han and Geng, Xin and Guo, Baining},
 title={Efficient Diffusion Training via {Min-SNR} Weighting Strategy},
 booktitle={Proceedings of the IEEE/CVF International Conference on Computer Vision},
 pages={7441--7451}, year={2023}
}

@article{hu2010robust,
  title={Robust camera calibration and player tracking in broadcast basketball video},
  author={Hu, Min-Chun and Chang, Ming-Hsiu and Wu, Ja-Ling and Chi, Lin},
  journal={IEEE Transactions on Multimedia},
  volume={13},
  number={2},
  pages={266--279},
  year={2010},
  publisher={IEEE}
}

@article{zhang2020multi,
  title={Multi-camera multi-player tracking with deep player identification in sports video},
  author={Zhang, Ruiheng and Wu, Lingxiang and Yang, Yukun and Wu, Wanneng and Chen, Yueqiang and Xu, Min},
  journal={Pattern Recognition},
  volume={102},
  pages={107260},
  year={2020},
  publisher={Elsevier}
}

@article{ghasemzadeh2021deepsportlab,
  title={Deepsportlab: a unified framework for ball detection, player instance segmentation and pose estimation in team sports scenes},
  author={Ghasemzadeh, Seyed Abolfazl and Van Zandycke, Gabriel and Istasse, Maxime and Sayez, Niels and Moshtaghpour, Amirafshar and De Vleeschouwer, Christophe},
  journal={arXiv preprint arXiv:2112.00627},
  year={2021}
}

@article{chen2009physics,
  title={Physics-based ball tracking and 3D trajectory reconstruction with applications to shooting location estimation in basketball video},
  author={Chen, Hua-Tsung and Tien, Ming-Chun and Chen, Yi-Wen and Tsai, Wen-Jiin and Lee, Suh-Yin},
  journal={Journal of Visual Communication and Image Representation},
  volume={20},
  number={3},
  pages={204--216},
  year={2009},
  publisher={Elsevier}
}

@inproceedings{somers2024soccernet,
  title={SoccerNet game state reconstruction: End-to-end athlete tracking and identification on a minimap},
  author={Somers, Vladimir and Joos, Victor and Cioppa, Anthony and Giancola, Silvio and Ghasemzadeh, Seyed Abolfazl and Magera, Floriane and Standaert, Baptiste and Mansourian, Amir M and Zhou, Xin and Kasaei, Shohreh and others},
  booktitle={2024 IEEE/CVF Conference on Computer Vision and Pattern Recognition Workshops (CVPRW)},
  pages={3293--3305},
  year={2024},
  organization={IEEE}
}

@inproceedings{golovkin2025broadcast,
  title={From broadcast to minimap: Achieving state-of-the-art soccernet game state reconstruction},
  author={Golovkin, Vladimir and Nemtsev, Nikolay and Shandyba, Vasyl and Udin, Oleg and Kasatkin, Nikita and Kononov, Pavel and Afanasiev, Anton and Ulasen, Sergey and Boiarov, Andrei},
  booktitle={2025 IEEE/CVF Conference on Computer Vision and Pattern Recognition Workshops (CVPRW)},
  pages={6010--6028},
  year={2025},
  organization={IEEE}
}

@inproceedings{oo2026broadcast2pitch,
  title={Broadcast2pitch: Game state reconstruction from unconstrained soccer videos},
  author={Oo, Yin May and Hwang, Yewon and Robbani, Muhammad Amrulloh and Chao, Vanyi and Jamsrandorj, Ankhzaya and Nguyen, Hoang Quoc and Mun, Kyung-Ryoul and Kim, Jinwook},
  booktitle={2026 IEEE/CVF Winter Conference on Applications of Computer Vision (WACV)},
  pages={4483--4493},
  year={2026},
  organization={IEEE}
}

@inproceedings{capellera2025unified,
  title={Unified uncertainty-aware diffusion for multi-agent trajectory modeling},
  author={Capellera, Guillem and Rubio, Antonio and Ferraz, Luis and Agudo, Antonio},
  booktitle={2025 IEEE/CVF Conference on Computer Vision and Pattern Recognition (CVPR)},
  pages={22476--22486},
  year={2025},
  organization={IEEE}
}

@inproceedings{yang2025unified,
  title={Unified multi-agent trajectory modeling with masked trajectory diffusion},
  author={Yang, Songru and Shi, Zhenwei and Zou, Zhengxia},
  booktitle={2025 IEEE/CVF International Conference on Computer Vision (ICCV)},
  pages={27563--27574},
  year={2025},
  organization={IEEE}
}

@article{rao2026gentac,
  title={GenTac: Generative Modeling and Forecasting of Soccer Tactics},
  author={Rao, Jiayuan and Gui, Tianlin and Wu, Haoning and Wang, Yanfeng and Xie, Weidi},
  journal={arXiv preprint arXiv:2604.11786},
  year={2026}
}

@misc{linou_sportvu,
  author = {Linou, Kostya},
  year = {n.d.},
  title = {{NBA} Player Movements: Public {SportVU} Tracking Logs},
  howpublished = {\url{https://github.com/linouk23/NBA-Player-Movements}},
  note = {Accessed: 2026-11-14}
}

@article{stanczyk2026mcbyteplusplus,
  author = {Stanczyk, Tomasz and Yoon, Seongro and Bremond, Francois},
  title = {Training-Free Long-Term Multi-Object Tracking for Sports Video Analytics},
  journal = {arXiv preprint arXiv:2608.15688},
  year = {2026}
}

@inproceedings{robinson2026rfdetr,
  title = {{RF-DETR}: Real-Time Detection Transformer},
  author = {Robinson, Isaac and Robicheaux, Peter and Popov, Matvei and Ramanan, Deva and Peri, Neehar},
  booktitle = {International Conference on Learning Representations},
  year = {2026},
  url = {https://arxiv.org/abs/2511.09554}
}

@article{oquab2023dinov2,
  title = {{DINOv2}: Learning Robust Visual Features without Supervision},
  author = {Oquab, Maxime and Darcet, Timoth{\'e}e and Moutakanni, Theo
    and Vo, Huy V. and Szafraniec, Marc and Khalidov, Vasil
    and Fernandez, Pierre and Haziza, Daniel and Massa, Francisco
    and El-Nouby, Alaaeldin and Howes, Russell and Huang, Po-Yao
    and Xu, Hu and Sharma, Vasu and Li, Shang-Wen and Galuba, Wojciech
    and Rabbat, Mike and Assran, Mido and Ballas, Nicolas
    and Synnaeve, Gabriel and Misra, Ishan and Jegou, Herve
    and Mairal, Julien and Labatut, Patrick and Joulin, Armand
    and Bojanowski, Piotr},
  journal = {arXiv preprint arXiv:2304.07193},
  year = {2023}
}

@misc{qwen2026qwen35,
  title = {{Qwen3.5}: Towards Native Multimodal Agents},
  author = {{Qwen Team}},
  month = feb,
  year = {2026},
  url = {https://qwen.ai/blog?id=qwen3.5}
}

@misc{ppocr2020,
  title         = {{PP-OCR}: A Practical Ultra Lightweight {OCR} System},
  author        = {Du, Yuning and Li, Chenxia and Guo, Ruoyu and
                   Yin, Xiaoting and Liu, Weiwei and Zhou, Jun and
                   Bai, Yifan and Yu, Zilin and Yang, Yehua and
                   Dang, Qingqing and Wang, Haoshuang},
  year          = {2020},
  eprint        = {2009.09941},
  archivePrefix = {arXiv},
  primaryClass  = {cs.CV},
  url           = {https://arxiv.org/abs/2009.09941}
}

@inproceedings{maglo2022kalicalib,
  title     = {{KaliCalib}: A Framework for Basketball Court Registration},
  author    = {Maglo, Adrien and Orcesi, Astrid and Pham, Quoc-Cuong},
  booktitle = {Proceedings of the 5th International ACM Workshop
               on Multimedia Content Analysis in Sports},
  year      = {2022},
  doi       = {10.1145/3552437.3555701}
}

@inproceedings{zhai2023siglip,
  title     = {Sigmoid Loss for Language Image Pre-Training},
  author    = {Zhai, Xiaohua and Mustafa, Basil and
               Kolesnikov, Alexander and Beyer, Lucas},
  booktitle = {Proceedings of the IEEE/CVF International Conference
               on Computer Vision (ICCV)},
  pages     = {11975--11986},
  year      = {2023}
}

@misc{zhao2026plnba,
  title         = {{PL-NBA}: A Possession-level Universal Basketball
                   Video Dataset Supporting Multiple Visual
                   Understanding Tasks},
  author        = {Zhao, Yunhao and Sun, Haoying and Li, Jiarui and
                   Wang, Zhuming and Jing, Ya and Shu, Xiangbo and
                   Wu, Lifang and Chen, Changwen},
  year          = {2026},
  eprint        = {2608.19646},
  archivePrefix = {arXiv},
  primaryClass  = {cs.CV},
  url           = {https://arxiv.org/abs/2608.19646}
}

@misc{roboflow2026basketballcourt22,
  author       = {{Roboflow}},
  title        = {{basketball-court-detection-2}:
                  Court Keypoint Detection Model, Version 22},
  year         = {2026},
  howpublished = {\url{https://universe.roboflow.com/roboflow-jvuqo/basketball-court-detection-2/model/22}},
  note         = {Roboflow Universe.
                  RF-DETR Preview Keypoint Detection (X Large).
                  Accessed: 2026-11-17}
}
}
\clearpage
\setcounter{figure}{3}
\appendix

\makeatletter
\newcommand{\appcontentsentry}[1]{\noindent
  \hyperref[#1]{\ref*{#1}.\enspace{\let\texorpdfstring\@secondoftwo\nameref*{#1}}}%
  \nobreak\dotfill\nobreak\makebox[1.5em][r]{\pageref{#1}}\par}
\makeatother
\onecolumn
\pdfbookmark[1]{Supplementary Material}{supplement}
\vspace*{2\baselineskip}
\begin{center}
\begin{minipage}{0.86\textwidth}
{\centering
{\Large\bfseries Supplementary Material}
\par}
\vspace{2\baselineskip}
\noindent{\large\bfseries Contents}\par
\setlength{\parskip}{0.85\baselineskip}
\appcontentsentry{app:dataset}
\appcontentsentry{app:gen}
\appcontentsentry{app:supp}
\appcontentsentry{app:tactic}
\appcontentsentry{app:metrics}
\appcontentsentry{app:experiment_details}
\end{minipage}
\end{center}

\twocolumn

\section{CourtBench: Dataset Construction and Annotations}
\label{app:implementation}
\label{app:dataset}

\subsection{Raw Data Sources}
\label{app:data_sources}
We pair NBA broadcasts with SportVU~\cite{linou_sportvu} tracking records to construct CourtBench-GSR. The available SportVU records cover 632 games from the 2015--2016 NBA season. For CourtBench-Tactic, we use PL-NBA~\cite{zhao2026plnba} broadcast clips from the 2022--2023 season and their event labels, timestamps, player names, and descriptions. We use this subset exclusively for tactic evaluation.

\subsection{Construction of CourtBench-GSR}
\label{app:gsr_construction}
Each CourtBench-GSR clip pairs a $1280\times720$, 25\,fps broadcast with player XY and ball XYZ trajectories in meters on the same timeline. Each frame carries a court-view label and each entity carries a geometric visibility label. We construct these annotations by aligning the game clocks, refining the alignment with player motion, and projecting the aligned trajectories into the camera view.

\paragraph{OCR-based coarse temporal alignment.}
\label{app:alignment}
We first sample the full-game broadcast videos at 2\,fps and apply PaddleOCR~\cite{ppocr2020} to read the game clock from the scorebug. Matching these readings to SportVU records within the same period establishes an approximate correspondence between the full-game video timeline and the tracking data. This correspondence allows sequences identified in SportVU to be located and extracted from the broadcast video.

\paragraph{Clip selection.}
\label{app:curation}
We select offensive sequences in which the ball advances from one baseline across midcourt into the opposite half, then extract the corresponding broadcast clips. We discard sequences with substantial gaps in SportVU tracking, inconsistent clocks, incorrect player counts, or insufficient temporal coverage. Clips from the same game stay in the same split.

\paragraph{Non-court-view identification.}
To identify court views before calibration, SigLIP~\cite{zhai2023siglip} compares each sampled image against six text classes: wide-angle court play, front/back player close-ups, bench, statistics graphics, and crowd. At 25\,fps, every fifth frame is classified. A sample is non-court-view when its court-class score does not exceed the maximum alternative-class score; this label is extended five frames in each direction. Four consecutive non-court samples near the beginning also extend the interval to the clip start. The labels preserve all original frames. This classifier distinguishes visual view types and does not independently verify whether a court-view image is a replay.

\paragraph{Visual tracking and jersey recognition.}
We use McByte++~\cite{stanczyk2026mcbyteplusplus} for player tracking and RF-DETR~\cite{robinson2026rfdetr} with C-BIoU association for ball tracking. For jersey recognition, multiple player crops from the same tracklet are jointly provided to Qwen3.5-9B~\cite{qwen2026qwen35} to identify jersey color and number. These attributes are then used to associate player tracklets with SportVU records for motion-based temporal refinement.

\paragraph{Motion-based fine alignment.}
We approximate each player's foot position in the image by the midpoint of the bottom edge of their bounding box. For each candidate time offset, we pair these image points with the same players' SportVU court positions at the shifted times. Within each short window, we pool these pairs across players and frames and fit a shared court-to-image affine map by least squares. The fit allows a common image translation that varies linearly over the window to account for camera motion. We apply the best offset if at least four valid windows support the fit and the median pixel error falls by at least 8\% relative to clock alignment. For clips refined this way, we interpolate between SportVU samples at most 0.12\,s apart and leave longer gaps unlabeled.

\paragraph{Camera geometry and visibility labels.}
To simulate players leaving the broadcast frame during trajectory-completion training, we need only an approximate outline of the court area in view. We estimate a court-to-image homography from keypoints detected by KaliCalib~\cite{maglo2022kalicalib} and smooth the estimates within each shot. Projecting SportVU ground positions into the image lets us label each position as inside the frame, outside it, or near its boundary. Visibility is unknown for non-court views or when geometry, position, or timing is unreliable. For the ball, we use its ground projection regardless of height. During fine-tuning, only valid positions labeled inside the frame serve as observations.

\paragraph{Manual cleaning.}
A single reviewer then inspected the candidate test clips for video--SportVU consistency, temporal alignment, and the accuracy of the non-court-view annotations. The reviewer excluded samples whose SportVU records did not correspond to the video. For samples with visibly incorrect temporal alignment, the reviewer manually adjusted the offset by comparing the timing of players crossing the midcourt or three-point line, as well as passing actions, between the video and SportVU trajectories. The reviewer also checked non-court-view annotations and manually specified the affected temporal ranges when the labels were incorrect.

These corrections preserve the video frames and update the aligned coordinates or frame-level view labels. The final test set contains 541 reviewed clips. Among these, 45 received temporal corrections and 16 received non-court-view corrections, with one clip receiving both. This review focused on temporal alignment and view labels; detection, tracking, jersey recognition, and automatic identity associations were not manually verified.

For the 45 manually retimed clips, each video frame is assigned the nearest original SportVU sample in the same game and period. The target timestamp combines the automatically aligned clip start, video time, and the manual offset correction. Equidistant matches select the earlier sample; duplicate source timestamps retain their first record. Each video frame takes all entities from that one source sample, without coordinate interpolation, smoothing, or completion. We recompute visibility from the retimed positions using the same camera geometry. Missing source entities remain invalid. We require a timestamp discrepancy no greater than 40\,ms. Across the 16,863 affected video frames, the maximum discrepancy is 21\,ms; this measures nearest-sample quantization relative to the requested timestamp, not physical video--trajectory synchronization error.

Table~\ref{tab:app_gsr_data} gives the game-disjoint CourtBench-GSR splits.

\begin{table}[!htb]
\centering\footnotesize
\caption{CourtBench-GSR splits. Duration sums clip lengths at 25\,fps, including overlaps within a game.}
\label{tab:app_gsr_data}
\setlength{\tabcolsep}{3pt}
\begin{tabular*}{\linewidth}{@{\extracolsep{\fill}}lrrrr@{}}
\toprule
Split & Games & Clips & Frames & Hours\\
\midrule
Train & 79 & 5,091 & 2,163,036 & 24.0337\\
Validation & 10 & 599 & 253,387 & 2.8154\\
Test & 9 & 541 & 226,586 & 2.5176\\
\midrule
Total & 98 & 6,231 & 2,643,009 & 29.3668\\
\bottomrule
\end{tabular*}
\end{table}

\FloatBarrier

\subsection{Construction of CourtBench-Tactic}
\label{app:tactic_construction}
PL-NBA supplies pass, shot, and handoff events. We retain its passer and receiver annotations. A single reviewer watched every selected clip and identified the giver, receiver, and their respective defenders for each existing handoff. The reviewer also annotated on-ball screens, recording the ball handler, screener, and their respective defenders. A screen begins when the screener sets both feet and establishes the screen and ends when the screener starts moving again. Table~\ref{tab:app_tactic_data} summarizes the 392 clips. They contain 1,310 annotated events, and a clip can contain multiple events.

\begin{table}[!htb]
\centering\footnotesize
\caption{CourtBench-Tactic dataset statistics. All videos are $1920\times1080$ at 60\,fps. Durations are expressed in minutes:seconds.}
\label{tab:app_tactic_data}
\setlength{\tabcolsep}{2pt}
\begin{tabular*}{\linewidth}{@{\extracolsep{\fill}}llrrr@{}}
\toprule
Game & Date & Clips & Duration & Frames\\
\midrule
MIN--NYK & 2022-11-07 & 200 & 39:58 & 143,880\\
IND--ORL & 2022-11-19 & 192 & 41:13 & 148,380\\
\midrule
Total & --- & 392 & 81:11 & 292,260\\
\bottomrule
\end{tabular*}
\end{table}

\FloatBarrier

\subsection{Data for Trajectory Completion}
\label{app:completion_data_construction}
Both datasets in Table~\ref{tab:app_completion_data} provide SportVU ground truth for the ten players (XY) and the ball (XYZ). In the pretraining corpus, synthetic masks specify which positions to hide. CourtBench-GSR pairs the trajectories with broadcast video and provides a visibility label for each player and the ball at each frame. Valid positions inside the camera view serve as observations. Valid positions outside the view, near its boundary, or of unknown visibility serve as completion targets. The SportVU pretraining games exclude all CourtBench-GSR validation and test games.

\begin{table}[!htb]
\centering\footnotesize
\caption{Trajectory completion datasets. Each dataset is split by game.}
\label{tab:app_completion_data}
\setlength{\tabcolsep}{3pt}
\begin{tabular*}{\linewidth}{@{\extracolsep{\fill}}lll@{}}
\toprule
 & SportVU corpus & CourtBench-GSR\\
\midrule
Training stage & Pretraining & Fine-tuning\\
Games (train/val/test) & 87 / 11 / 11 & 79 / 10 / 9\\
Examples per epoch & $9{,}322 \times 4 = 37{,}288$ & 5,164\\
Mask source & Synthetic gaps & Broadcast visibility labels\\
\bottomrule
\end{tabular*}
\end{table}

\FloatBarrier

\section{CourtNet-GSR-Gen: Implementation Details}
\label{app:gen}
\label{app:reconstruction}
\subsection{Tracking \& Identification}
\label{app:gen_tracking}
McByte++~\cite{stanczyk2026mcbyteplusplus} tracks players independently in each continuous court-view segment, restarting at shot boundaries and after non-court-view intervals. RF-DETR~\cite{robinson2026rfdetr} detects the ball, and C-BIoU links its detections. Non-court-view frames retain their timestamps and carry no player or ball boxes. For each player tracklet, Qwen3.5-9B~\cite{qwen2026qwen35} reads the jersey color and number from up to ten uniformly sampled court-view crops, using the two manually specified team colors for that game. Unreadable numbers remain unknown. Within each clip, we join tracklets with the same color and known number, including across non-court-view gaps. We link remaining groups only if every cross-group tracklet pair has matching colors, compatible numbers, no shared observation frame, and OSNet cosine similarity of at least 0.9. The main experiments reuse these precomputed tracks, identities, and jersey attributes.

\subsection{Training Objectives}
\label{app:gen_losses}
We train CourtNet-GSR-Gen with the weighted objective
\begin{equation}
\begin{aligned}
\mathcal L ={}&
 \lambda_{\mathrm{pos}}\mathcal L_{\mathrm{pos}}
 +\lambda_{\mathrm{motion}}\mathcal L_{\mathrm{motion}}
 +\lambda_{\mathrm{anchor}}\mathcal L_{\mathrm{anchor}}\\
 &+\lambda_{\mathrm{res}}\mathcal L_{\mathrm{res}}
 +\lambda_{\mathrm{unc}}\mathcal L_{\mathrm{unc}}
 +\lambda_{\mathrm{vis}}\mathcal L_{\mathrm{vis}}.
\end{aligned}
\label{eq:app_gen_loss}
\end{equation}
Let $\langle\cdot\rangle_g$ denote a mean over valid targets of type $g$ (players $p$ or ball $b$) within each window, followed by a mean over windows. An empty target set contributes zero for that window. Table~\ref{tab:app_gen_loss_settings} gives the weights, smooth-$L_1$ thresholds, and motion lags.

\paragraph{Position.}
For entity $i$ at time $t$, let $\mathbf e_{it}=\widehat{\mathbf x}_{it}-\mathbf x_{it}$ be the error between the predicted and SportVU positions in meters (player XY or ball XYZ). Writing $\rho_\beta$ for the smooth-$L_1$ penalty with threshold $\beta$, summed over coordinates, we minimize
\begin{equation}
\mathcal L_{\mathrm{pos}}
= \sum_{g\in\{p,b\}}
  \big\langle \rho_{\beta_{\mathrm{pos}}}(\mathbf e_{it}) \big\rangle_g .
\end{equation}
The two means give equal weight to players and the ball. A player target requires an observed box matched to a SportVU trajectory. A valid ball position provides supervision even when its image box is missing.

\paragraph{Motion.}
For a lag $d$, the difference between the predicted and SportVU displacements of the same entity is $\mathbf e_{i,t+d}-\mathbf e_{it}$. Averaging this penalty over the set of lags $\mathcal D$ gives
\begin{equation}
\mathcal L_{\mathrm{motion}}
= \frac{1}{|\mathcal D|}\sum_{d\in\mathcal D}\sum_{g\in\{p,b\}}
  \big\langle \rho_{\beta_{\mathrm{mot}}}
  (\mathbf e_{i,t+d}-\mathbf e_{it}) \big\rangle_{g,d} .
\end{equation}
Here $\langle\cdot\rangle_{g,d}$ uses pairs with valid targets at both endpoints in the same shot. A constant position offset cancels in the displacement error.

\paragraph{Reference point.}
Let $\mathbf b_{it}$ be the bottom center of a player's box and $\mathbf a_{it}$ the learned image point projected onto the court. Their squared distance in normalized image coordinates gives the reference-point penalty
\begin{equation}
\mathcal L_{\mathrm{anchor}}
= \big\langle \|\mathbf a_{it}-\mathbf b_{it}\|_2^2 \big\rangle_p .
\end{equation}
This keeps the learned point near the feet while allowing it to shift with the player's pose.

\paragraph{Residual.}
Let $\mathbf x^{\mathrm{proj}}_{it}$ be the court position obtained by projecting $\mathbf a_{it}$ with the frame's shared image-to-court mapping. The final player prediction adds a correction in meters whose squared length defines
\begin{equation}
\mathcal L_{\mathrm{res}}
= \big\langle \|\widehat{\mathbf x}_{it}-\mathbf x^{\mathrm{proj}}_{it}\|_2^2
  \big\rangle_p .
\end{equation}
This encourages the shared projection to explain most of each player's position.

\paragraph{Uncertainty.}
For player $i$, the model predicts a standard deviation $\sigma_{it}$ in meters, shared by the two court axes. The corresponding isotropic Gaussian negative log-likelihood, up to an additive constant, is
\begin{equation}
\mathcal L_{\mathrm{unc}}
= \left\langle
  \frac{\operatorname{sg}(\|\mathbf e_{it}\|_2^2)}{2\sigma_{it}^2}
  + 2\log\sigma_{it}
  \right\rangle_p .
\end{equation}
The stop-gradient operator $\operatorname{sg}$ holds the measured error fixed while this term fits the uncertainty estimate.

\paragraph{Observation.}
Let $o_{it}\in\{0,1\}$ indicate whether player track $i$ has an observed box at time $t$, and let $q_{it}$ be the predicted probability of that observation. The binary cross-entropy loss is
\begin{equation}
\mathcal L_{\mathrm{vis}}
= -\big\langle o_{it}\log q_{it}
  +(1-o_{it})\log(1-q_{it}) \big\rangle_{\mathrm{track}} .
\end{equation}
Here the mean covers all real player tracks and nonpadded frames. A missing box contributes a negative example even when the player has no coordinate target.

\begin{table}[htb]
\centering
\caption{Loss weights and settings for CourtNet-GSR-Gen. The smooth-$L_1$ thresholds are in meters and motion lags are in sampled frames.}
\label{tab:app_gen_loss_settings}
\footnotesize
\begin{tabular*}{\linewidth}{@{\extracolsep{\fill}}lrlr@{}}
\toprule
Weight & Value & Weight & Value\\
\midrule
$\lambda_{\mathrm{pos}}$ & 1 & $\lambda_{\mathrm{res}}$ & 0.015\\
$\lambda_{\mathrm{motion}}$ & 0.75 & $\lambda_{\mathrm{unc}}$ & 0.01\\
$\lambda_{\mathrm{anchor}}$ & 0.5 & $\lambda_{\mathrm{vis}}$ & 0.02\\
\midrule
\multicolumn{3}{@{}l}{Smooth-$L_1$ thresholds $\beta_{\mathrm{pos}}$, $\beta_{\mathrm{mot}}$} & 0.25, 0.10\\
\multicolumn{3}{@{}l}{Motion lags $\mathcal D$} & $\{1,3,6\}$\\
\bottomrule
\end{tabular*}
\end{table}

\subsection{Training Configuration}
\label{app:gen_configuration}
\paragraph{Optimization and model selection.}
Training uses 32-sample windows at 12.5\,Hz, restricted to individual court-view shots, with a training stride of 32. Tracking, jersey recognition and identity association supply fixed inputs. The six losses first train the localization modules alone, then also update the encoder's last four blocks and its projection and normalization parameters. Table~\ref{tab:app_gen_training} summarizes the two stages. Both use AdamW with weight decay $10^{-4}$ and a cosine learning-rate schedule. The checkpoint minimizes the equal-weight mean of validation player XY and ball XYZ errors, each first averaged per clip. The ball component of this selection metric requires a valid image observation, although ball training also supervises missing-box frames. The selected visual weights are retained for the final evaluation after test-annotation corrections; no retraining or model selection uses test scores.
\begin{table}[!htb]
\centering\footnotesize
\caption{Training configuration of CourtNet-GSR-Gen. Learning rates are initial values; batch sizes are global. Epochs are the recorded completed training epochs.}
\label{tab:app_gen_training}
\setlength{\tabcolsep}{3pt}
\begin{tabular*}{\linewidth}{@{\extracolsep{\fill}}lcc@{}}
\toprule
Setting & Frozen-encoder stage & Joint stage\\
\midrule
Global batch size & 128 & 64\\
Localization learning rate & $6\times10^{-4}$ & $5\times10^{-5}$\\
Visual learning rate & Frozen & $5\times10^{-6}$\\
Completed epochs & 26 & 15\\
\bottomrule
\end{tabular*}
\end{table}

\FloatBarrier

\section{CourtNet-GSR-Supp: Trajectory Completion Details}
\label{app:supp}

\subsection{Denoising Architecture}
\label{app:supp_architecture}
At diffusion step $s$, the denoiser takes the current noisy trajectory $\mathbf X_s$ and estimates the clean player XY and ball XYZ coordinates at each missing position. Its output head predicts a per-frame correction $\mathbf R_\theta$ to the observation-derived motion prior $\mathbf P$,
\begin{equation}
\widehat{\mathbf X}_0=\mathbf P+\mathbf g\odot\mathbf R_\theta.
\label{eq:app_supp_prediction}
\end{equation}
The gate $\mathbf g$ tapers the correction near the observations bracketing an internal gap and equals one in a one-sided gap. During sampling, missing positions start as Gaussian noise. At each intermediate step, the DDPM sampler~\cite{ho2020ddpm} combines $\widehat{\mathbf X}_0$ and $\mathbf X_s$ with weights set by the cosine noise schedule, then adds Gaussian noise to obtain $\mathbf X_{s-1}$. The last of the 100 steps returns the clean estimate directly. Observed coordinates stay fixed throughout.

The prior also enters the network as an input. For each entity, the denoiser encodes five consecutive frames as one token using the noisy coordinates, masked observations, motion prior, observation and validity masks, and mean timestamp. Each token receives a diffusion-step embedding and a type embedding distinguishing the two teams and the ball. In each Transformer block, a token first attends to the same entity across time in both directions, then to all ten players and the ball within the same five-frame interval. Base and Large use this same block at the depths and widths shown in Table~\ref{tab:app_supp_sizes}.

\begin{table}[!htb]
\centering\small
\caption{Denoiser sizes for the Base and Large models compared in Table~\ref{tab:gsrsupp_ablation}.}
\label{tab:app_supp_sizes}
\begin{tabular}{lrr}
\toprule
 & Base & Large \\
\midrule
Transformer blocks & 8 & 12 \\
Hidden dimension & 384 & 512 \\
Parameters (millions) & 20.14 & 52.59 \\
\bottomrule
\end{tabular}
\end{table}

\subsection{Two-stage Training}
\label{app:augmentation}
Each SportVU window yields four examples per epoch. We use the full window and three random crops of 125--250, 250--500 and 125--$N$ frames, where $N$ is the window length. Crop bounds are capped at $N$. We sample crop lengths and start frames uniformly and randomly permute the five player slots within each team. This gives $7.22\times$ as many examples per epoch as fine-tuning (Table~\ref{tab:app_completion_data}).

Player masks simulate a ball-following camera (35\%), internal gaps (25\%), a missing prefix (10\%), a missing suffix (10\%) or mixed gaps (20\%). For internal and endpoint gaps, lengths are drawn uniformly from 50--150 frames (85\%) or 17--50 frames (15\%), with the upper bound capped 25 frames below the crop length. Independently, the ball stays visible (20\%) or receives short (50\%), long (20\%) or mixed gaps (10\%). Short gaps span 1--10 frames and long gaps 13--75 frames.

Fine-tuning uses fixed CourtBench-GSR windows with recorded visibility masks. At both training stages, observed ground-truth positions determine the motion prior and gate. At inference, Gen supplies these positions.

\begin{table}[!htb]
\centering\footnotesize
\caption{CourtNet-GSR-Supp optimization settings. Each stage starts with a fresh AdamW optimizer and uses cosine learning-rate decay over elapsed training time.}
\label{tab:app_supp_training}
\setlength{\tabcolsep}{3pt}
\begin{tabular*}{\linewidth}{@{\extracolsep{\fill}}lcc@{}}
\toprule
Setting & Pretraining & Fine-tuning \\
\midrule
Learning rate / warmup steps & $10^{-4}$ / 500 & $10^{-5}$ / 200 \\
EMA decay & 0.999 & 0.995 \\
Effective batch size & \multicolumn{2}{c@{}}{1,024 sequences} \\
Weight decay / gradient clip & \multicolumn{2}{c@{}}{$10^{-4}$ / 1.0} \\
Velocity weight / SNR cap & \multicolumn{2}{c@{}}{0.01 / 5} \\
Validation draws per sequence & \multicolumn{2}{c@{}}{20} \\
\bottomrule
\end{tabular*}
\end{table}

Table~\ref{tab:app_supp_training} gives the optimization settings. The loss weights normalized position and velocity MSE by the clipped signal-to-noise ratio. Position targets are valid hidden coordinates. Velocity targets span adjacent valid positions with at least one hidden endpoint. Within each sequence, pretraining gives equal weight to the players as a group and to the ball. Fine-tuning gives equal weight to each entity with valid targets. For each stage, we select the exponential moving average (EMA) checkpoint with the lowest validation avgADE under the same weighting.

\section{CourtNet-Tactic: Rule-based Recognition}
\label{app:tactic}
\noindent
For the court-view clips in Table~\ref{tab:tactic_recognition}, CourtNet-Tactic takes player XY and ball XYZ from Gen before completion. It uses predicted player identities and a manually verified mapping from jersey colors to teams for each game. We fixed the hand-designed rules in Table~\ref{tab:tactic_rule_thresholds} before evaluation and applied them across both games. Section~\ref{app:tactic_matching} defines the matching protocol, and Table~\ref{tab:tactic_recognition_full} reports per-class results.

\twocolumn[{
\begin{minipage}{\textwidth}
\captionsetup{type=table,position=top}
\caption{\textbf{CourtNet-Tactic recognition rules.} The two shot classes share one detection rule. Distance and speed thresholds are rounded.}
\label{tab:tactic_rule_thresholds}
\small
\setlength{\tabcolsep}{4pt}
\begin{tabular*}{\linewidth}{@{\extracolsep{\fill}}>{\raggedright\arraybackslash}p{0.12\linewidth}>{\raggedright\arraybackslash}p{0.39\linewidth}>{\raggedright\arraybackslash}p{0.26\linewidth}>{\raggedright\arraybackslash}p{0.17\linewidth}@{}}
\toprule
\textbf{Event} & \textbf{Trajectory cues} & \textbf{Predicted interval} & \textbf{Participant roles} \\
\midrule
Pass &
Control shifts between teammates within 2.0\,s. Horizontal ball displacement reaches 0.61\,m and peak horizontal speed reaches 1.83\,m/s. Handoffs and shot-related rebounds are excluded. &
Last stable control by the passer to first stable control by the receiver. &
Passer and receiver \\
\addlinespace
Handoff &
Teammates exchange control in the frontcourt within 1.89\,m of each other. Ball height stays at or below 2.74\,m near the transfer. The receiver moves at least 0.30\,m over the next 1.05\,s. &
Period of close contact around the exchange, extended to include the transfer time. &
Giver, receiver, and their respective defenders \\
\addlinespace
On-ball screen &
The handler keeps control and moves past a slow-moving teammate. The teammate comes within 1.28\,m of the handler's nearest defender and within 1.83\,m of the handler's path. &
First to last qualifying frame for the pair, extended by 0.12\,s at each end. &
Handler, screener, and their respective defenders \\
\addlinespace
2-/3-point shot &
The ball rises at least 0.61\,m and travels toward the rim after release. The shooter's position at release determines the shot class. &
From the shooter's last control at ball height $\leq 1.83$\,m to closest rim approach at or after the apex, or descent to $\leq 2.13$\,m. &
Shooter \\
\bottomrule
\end{tabular*}
\par\smallskip
\textit{Handoffs and screens.} For handoffs, the rule combines control stability, player proximity, ball height, and receiver movement. For screens, it combines the handler's control and path with the screener's motion and position relative to the defense. We assign two distinct defenders by minimizing the sum of the two mean attacker--defender distances before the event. Defender roles remain unknown when observations are insufficient.
\end{minipage}
\par\bigskip
}]

\FloatBarrier
\section{Evaluation and Comparison Protocols}
\label{app:metrics}
\subsection{Comparison Settings}
\label{app:baseline_comparison}
\label{app:golden_protocol}
Gen and RF-DETR-H share the supplied player tracks, predicted jersey attributes, shot and view labels, and manually confirmed team colors. Neither visual method produces coordinates in non-court views. RF-DETR-H projects box bottom-centers with a per-frame homography from a fixed court-keypoint detector~\cite{roboflow2026basketballcourt22}. A failed calibration leaves that frame's player positions missing.

\par\medskip\noindent
\begin{minipage}{\linewidth}
\captionof{table}{\textbf{Inputs and eligibility for trajectory completion.} Fractions count eligible clips out of all clips scored.}
\label{tab:protocol_completion_inputs}
\small
\setlength{\tabcolsep}{3pt}
\begin{tabular*}{\linewidth}{@{\extracolsep{\fill}}l>{\raggedright\arraybackslash}p{0.24\linewidth}>{\raggedright\arraybackslash}p{0.27\linewidth}@{}}
\toprule
 & \textbf{Gen} & \textbf{RF-DETR-H}\\
\midrule
Ball input to Supp & Predicted XYZ & Valid GT XYZ, all views\\
Outputs scored & Players, ball & Players only\\
\addlinespace
Predicted team groups & 413/541 & 414/541\\
Curated team groups & 45/45 & 45/45\\
\bottomrule
\end{tabular*}
\end{minipage}
\par\medskip
\noindent\textit{Automatic tracks.}
Completion requires a ball anchor and five tracks per team with at least one coordinate each. Within each predicted team, we select the five tracks with the most observed positions. Interpolation and Supp (Base/Large) share these slots and missing-position masks within each coordinate method. They preserve observed positions and unselected tracks. All 541 clips from nine held-out games enter scoring, including skipped clips (Table~\ref{tab:app_completion_scope}).

\noindent\textit{Curated tracks.}
We randomly selected five clips per game, reconnected player fragments, and retained all observations at their original box coordinates. Completion uses the ten curated identities and their fixed team groups. Scoring uses the predicted team and jersey number for each track. Table~\ref{tab:app_same45} gives the automatic control on the same 45 clips.

\noindent\textit{Gap filling.}
Offline interpolation uses timestamps inside gaps and endpoint velocities for extrapolation. Supp fills missing positions with the mean of 20 trajectory samples. The GT ball conditions learned completion for RF-DETR-H and is excluded from scoring.

\subsection{GSR Scoring}
\label{app:gsr_metrics}
\label{app:scoring_support}
On the original video timeline, we score frames with ten valid player XY annotations, including occluded and off-screen players. We count valid ball XYZ annotations independently. Coordinates must be finite and marked valid.

\par\medskip\noindent
\begin{minipage}{\linewidth}
\captionof{table}{\textbf{Frames used for GSR evaluation.} Each frame in the player column contributes ten player instances.}
\label{tab:protocol_scored_frames}
\small
\begin{tabular*}{\linewidth}{@{\extracolsep{\fill}}lrrr@{}}
\toprule
 & \textbf{Video} & \textbf{Frames with} & \textbf{Frames with}\\
\textbf{View} & \textbf{frames} & \textbf{10 valid players} & \textbf{valid ball XYZ}\\
\midrule
\multicolumn{4}{@{}l}{\textit{Full test set (541 clips)}}\\
All & 226,586 & 226,479 & 225,891\\
Court & 208,500 & 208,413 & 207,919\\
Non-court & 18,086 & 18,066 & 17,972\\
\midrule
\multicolumn{4}{@{}l}{\textit{Curated subset (45 clips)}}\\
All & 18,758 & 18,758 & 18,739\\
Court & 17,075 & 17,075 & 17,056\\
Non-court & 1,683 & 1,683 & 1,683\\
\bottomrule
\end{tabular*}
\end{minipage}
\par\medskip
For tracking, a court-plane distance $d$ has similarity
\begin{equation}
 s_{\mathrm{XY}}(d)=0.05^{(d/\tau)^2}, \qquad \tau=2\,\mathrm{m}.
 \label{eq:app_spatial_similarity}
\end{equation}
XY tracking uses this score directly (0.05 at 2\,m). GS tracking~\cite{somers2024soccernet} sets it to zero for a missing or incorrect prediction of a known GT team or number. Track associations are local to each clip and view subset.

\par\medskip\noindent
\begin{minipage}{\linewidth}
\captionof{table}{\textbf{GSR matching and aggregation.} Distances are in meters. Missing predictions remain in the denominators of tracking, coverage, and success rates.}
\label{tab:protocol_gsr_scoring}
\small
\setlength{\tabcolsep}{3pt}
\begin{tabular*}{\linewidth}{@{\extracolsep{\fill}}l>{\raggedright\arraybackslash}p{0.72\linewidth}@{}}
\toprule
\textbf{Metric} & \textbf{Scoring rule}\\
\midrule
HOTA & At thresholds $0.05,0.10,\ldots,0.95$, pool detection counts and weight association accuracy by true positives across clips.\\
\addlinespace
IDF1 & Gate detections at similarity $\geq 0.5$, assign tracks one-to-one per clip, and pool identity counts.\\
\addlinespace
Player error & Match each frame by minimum total XY distance (Hungarian), without identity or distance gates. Pool matched distances.\\
\addlinespace
Ball error & At valid GT times with finite predictions, pool XYZ distances and report mean XY distance and mean absolute height error (Table~\ref{tab:ball_full}).\\
\addlinespace
Coverage & Matched players / valid player instances, or finite ball predictions / valid ball times.\\
\addlinespace
Ball SR@$r$ & Ball predictions with XYZ error $\leq r$ / valid ball times, for $r\in\{0.5,1,2\}$\,m.\\
\bottomrule
\end{tabular*}
\end{minipage}
\par\medskip
Finite projections outside the court are scored at their full distance. Errors are undefined when there are no matches or outputs. Game-macro scores weight games equally.

\subsection{Tactic Recognition}
\label{app:tactic_matching}
For all 392 clips, matching is one-to-one within each clip and class. Both boundary errors must be at most 1\,s (0.5\,s in the sensitivity analysis). Among maximum-cardinality matchings, we minimize the sum of the larger boundary error in each pair.

\par\medskip\noindent
\begin{minipage}{\linewidth}
\captionof{table}{\textbf{Tactic matching protocols.} Both pool event counts across the five classes before computing micro-F1.}
\label{tab:protocol_tactic_matching}
\small
\setlength{\tabcolsep}{3pt}
\begin{tabular*}{\linewidth}{@{\extracolsep{\fill}}l>{\raggedright\arraybackslash}p{0.25\linewidth}>{\raggedright\arraybackslash}p{0.42\linewidth}@{}}
\toprule
 & \textbf{Event-only} & \textbf{Identity-aware}\\
\midrule
Participants & Ignored & Predicted team and jersey number must match every ordered role in Table~\ref{tab:tactic_rule_thresholds}.\\
\addlinespace
GT events & 1,310 & 1,258\\
Passes & 709 & 657 with a known receiver\\
\bottomrule
\end{tabular*}
\end{minipage}
\par\medskip
The 52 passes with unknown receivers are excluded from identity-aware recall. After matching, we ignore at most one remaining prediction per excluded pass if its times and known roles agree. Other unmatched predictions count as false positives.

\subsection{Completion-Model Analysis}
\label{app:completion_metrics}
Table~\ref{tab:gsrsupp_ablation} evaluates completion on held-out SportVU trajectories. We supply GT coordinates only where the broadcast visibility mask marks an observation. Interpolation uses the motion prior with endpoint extrapolation and boundary slowdown. We compute the prior before splitting trajectories into windows, so it can use visible anchors outside a window.

\par\medskip\noindent
\begin{minipage}{\linewidth}
\captionof{table}{\textbf{Completion errors for one entity in one window.} Score valid hidden player XY and ball XYZ. Diffusion uses $K=20$ samples, deterministic methods $K=1$.}
\label{tab:protocol_completion_errors}
\small
\setlength{\tabcolsep}{3pt}
\begin{tabular*}{\linewidth}{@{\extracolsep{\fill}}l>{\raggedright\arraybackslash}p{0.74\linewidth}@{}}
\toprule
\textbf{Metric} & \textbf{Reduction over samples}\\
\midrule
avgADE@$K$ & For each sample, average Euclidean error over hidden times. Report the mean across samples.\\
\addlinespace
minADE@$K$ & Take the minimum of those sample errors. GT selects one trajectory per entity and window, spanning all its hidden times.\\
\addlinespace
CRPS & For each coordinate $y$, average $|Z-y|$ and subtract half the mean of $|Z-Z'|$ over all $K^2$ sample pairs. Average over coordinates and hidden times.\\
\bottomrule
\end{tabular*}
\end{minipage}
\par\medskip
Each slot averages over windows with a valid hidden target for that slot. Player averages the ten player slots, Ball uses the ball slot, and $\mathrm{Overall}=(10\,\mathrm{Player}+\mathrm{Ball})/11$.

\FloatBarrier

\onecolumn
\section{Additional Results and Analysis}
\label{app:experiment_details}

\newenvironment{appresultstable}
  {\par\medskip\noindent\begin{minipage}{\linewidth}\centering\small}
  {\end{minipage}\par\medskip}

\subsection{Ablation Protocols and Checkpoint Selection}
\label{app:completion_test_ablation}

\noindent\textbf{Common test targets for trajectory completion.}
Table~\ref{tab:gsrsupp_ablation} measures how well each method fills gaps when the observed positions and identities are correct. Of the 541 test clips from nine games, 538 meet the context and length requirements. They yield 548 windows, of which 546 contain at least one valid hidden target. All eight methods score the same 491,490 hidden player positions and 22,474 hidden ball positions. This filtering applies only to the completion experiment. The full-pipeline evaluation retains all 541 clips, including those where completion cannot run.

\par\medskip\noindent\textbf{Model comparisons.}
The Base variant without the motion prior removes the prior input, the residual connection to the prior, and its gate (Section~\ref{app:supp_architecture}). Direct regression retains the prior and Base backbone but predicts the trajectory in a single pass. We also supply the prior to the adapted SAITS and CSDI baselines. The pretrained variants use the additional SportVU trajectories, synthetic gaps, temporal crops and player permutations described in Section~\ref{app:augmentation}. Their comparison with training from scratch measures the combined effect of this pretraining procedure.

\par\medskip\noindent\textbf{Downstream training and checkpoint selection.}
We train all seven learned models on the same 5,164 windows with recorded visibility masks and validate on the same 610 windows. We use AdamW, an effective batch size of 1,024, seed 20261010 and a 168-hour limit. Before testing, we freeze the exponential moving average (EMA) checkpoint with the lowest validation ADE observed so far for each model. This score averages errors over entities with hidden targets within each window, then over windows. The test metrics average over windows for each entity slot first (Section~\ref{app:completion_metrics}).

\begin{appresultstable}
\captionof{table}{\textbf{Downstream training time and checkpoints used in Table~\ref{tab:gsrsupp_ablation}.} We report elapsed hours and cumulative optimizer steps. The last column shows the percentage decrease in best validation ADE after checkpoint selection through the end of the run.}
\label{tab:app_completion_budget}
\begin{tabular*}{\linewidth}{@{\extracolsep{\fill}}lrrrrr@{}}
\toprule
 & \multicolumn{2}{c}{Run end} & \multicolumn{2}{c}{Tested checkpoint} & Further decrease in\\
\cmidrule(lr){2-3}\cmidrule(lr){4-5}
Configuration & Hours & Step & Hours & Step & validation ADE (\%)\\
\midrule
Direct regression & 25.32 & 13,433 & 6.23 & 3,176 & 0.00\\
SAITS & 25.32 & 23,420 & 18.24 & 17,095 & 0.00\\
CSDI & 167.75 & 38,617 & 141.27 & 31,805 & 0.45\\
\midrule
Base, no prior & 168.00 & 106,102 & 145.66 & 90,181 & 0.74\\
Base, prior & 118.57 & 54,224 & 115.66 & 52,925 & 0.00\\
Base, prior + pretraining & 74.49 & 33,940 & 62.94 & 28,907 & 0.00\\
Large, prior + pretraining & 74.34 & 18,790 & 65.95 & 16,799 & 0.00\\
\bottomrule
\end{tabular*}
\par\smallskip\raggedright
SportVU pretraining added 70.19 hours each for Base and Large. Validation ran approximately every six hours for the first four rows and hourly for the last three.
\end{appresultstable}

\noindent\textbf{Effect of longer training.}
At 25 hours, validation ADE was still falling for CSDI and Base without the prior. We resumed both runs with their optimizer states, EMA weights and learning-rate schedules intact. By the end of training, best validation ADE fell from 1.325 to 1.135\,m for CSDI and from 3.209 to 0.884\,m for Base without the prior. With the prior, Base trained from scratch reached 0.733\,m. Comparing the two Base variants at the earlier cutoff for the no-prior run would therefore overstate the benefit of the prior.

Over the last five evaluations, the relative range of validation ADE was 0.49\% for CSDI, 0.74\% for Base without the prior and below 0.4\% for each prior-conditioned CourtNet variant. Direct regression worsened at all three evaluations after its selected checkpoint. SAITS had only one later evaluation. The checkpoints used in Table~\ref{tab:gsrsupp_ablation} came from 141.27 hours of training for CSDI and 145.66 hours for Base without the prior. Subsequent training reduced their best validation ADE by 0.45\% and 0.74\%, respectively (Table~\ref{tab:app_completion_budget}).

\par\medskip\noindent\textbf{Ball localization before completion.}
For Table~\ref{tab:gen_ball_context}, all three models use the same precomputed tracks and observations. Restricting temporal attention preserves the time encodings. Removing player tokens preserves the scene and camera tokens and the ball branch's temporal attention. We evaluate 32-sample windows with stride 16 at 12.5\,Hz and group court-view samples with valid ball ground truth by box availability in the current frame. Adjacent frames may still contain a box. The full model uses four GPUs and the ablations use gradient accumulation on one GPU, with the same effective batch sizes, training seed (20260919) and validation criterion (Section~\ref{app:gen_configuration}). The full pipeline uses the original frame rate and tracks merged by jersey attributes.

\clearpage
\subsection{Full-Test Player and Ball Reconstruction}
\label{app:full_test_reconstruction}

Gen estimates court coordinates from video, and Supp fills gaps on eligible tracks. All 541 clips from nine held-out games enter scoring, including skipped clips. Both coordinate methods use the shared inputs in Section~\ref{app:baseline_comparison}.

\begin{appresultstable}
\captionof{table}{\textbf{Player localization and completion targets.} Localization uses spatial matches on 208,413 court-view frames with complete player ground truth. Full-test gap counts include positions before the first observation (prefix) and after the last (suffix).}
\label{tab:court_position}\label{tab:app_completion_scope}\label{tab:app_gap_scope}
\setlength{\tabcolsep}{2pt}
\begin{tabular*}{\linewidth}{@{\extracolsep{\fill}}lrrrrrrrrr@{}}
\toprule
 & \multicolumn{5}{c}{Court-view localization} & \multicolumn{4}{c}{Completion inputs and filled player positions}\\
\cmidrule(lr){2-6}\cmidrule(lr){7-10}
Coordinates & Median (m) & P90 (m) & RMSE (m) & XY-IDF1 & GS-IDF1 & Eligible/skipped & Internal & Prefix & Suffix\\
\midrule
Gen & 0.240 & 0.530 & 0.496 & 83.557 & 73.484 & 413/128 & 170,489 & 202,457 & 95,556\\
RF-DETR-H & 0.455 & 1.116 & 6.436 & 72.837 & 63.764 & 414/127 & 174,147 & 203,333 & 96,166\\
\bottomrule
\end{tabular*}
\end{appresultstable}

\noindent Gen roughly halves the median and P90 localization errors. For RF-DETR-H, 990 matched positions have errors above 10\,m, including 38 above 100\,m, driving up its RMSE. Of the 468,502 player positions filled with Gen inputs, 63.6\% require extrapolation beyond a track's first or last observation.

\begin{appresultstable}
\captionof{table}{\textbf{Player tracking over the full timeline and during non-court views.} Both subsets include eligible and skipped clips with evaluable frames. On non-court views, no predictions yield zero scores (dashes in Table~\ref{tab:missing_view_reconstruction}). $^\dagger$RF-DETR-H gives learned completion ground-truth ball coordinates. CourtNet uses Gen ball estimates.}
\label{tab:app_full_player}
\setlength{\tabcolsep}{2pt}
\begin{tabular*}{\linewidth}{@{\extracolsep{\fill}}llrrrrrrrr@{}}
\toprule
 & & \multicolumn{4}{c}{Full timeline (2,264,790 player positions)} & \multicolumn{4}{c}{Non-court views (180,660 player positions)}\\
\cmidrule(lr){3-6}\cmidrule(lr){7-10}
Coordinates & Completion & XY-HOTA & GS-HOTA & XY-IDF1 & GS-IDF1 & XY-HOTA & GS-HOTA & XY-IDF1 & GS-IDF1\\
\midrule
\multirow{4}{*}{Gen} & None & 69.014 & 61.583 & 79.725 & 70.114 & 0.000 & 0.000 & 0.000 & 0.000\\
 & Interpolation & 66.892 & 59.861 & 76.831 & 67.474 & 28.403 & 26.156 & 28.261 & 24.070\\
 & Supp (B) & 69.618 & 62.255 & 79.115 & 69.507 & 40.172 & 37.454 & 42.729 & 38.094\\
 & Supp (L) & 69.957 & 62.472 & 79.476 & 69.660 & 40.829 & 38.031 & 42.969 & 38.117\\
\midrule
\multirow{4}{*}{RF-DETR-H} & None & 53.370 & 47.530 & 69.494 & 60.837 & 0.000 & 0.000 & 0.000 & 0.000\\
 & Interpolation & 50.653 & 45.405 & 65.394 & 57.329 & 23.220 & 21.915 & 20.540 & 17.848\\
 & Supp (B)$^{\dagger}$ & 51.415 & 46.009 & 66.124 & 57.933 & 28.091 & 26.100 & 26.785 & 22.987\\
 & Supp (L)$^{\dagger}$ & 51.489 & 46.038 & 66.269 & 57.997 & 28.049 & 25.940 & 26.636 & 22.731\\
\bottomrule
\end{tabular*}
\end{appresultstable}

\noindent\textbf{Recovery across view types.}
With Gen coordinates, Large gains 11.88 GS-HOTA points over interpolation on non-court views. Across the full timeline, it gains 0.89 points over no completion, improving in eight of nine games. Detection recall rises from 58.278 to 64.754, while precision falls from 78.811 to 68.435 and GS-IDF1 falls from 70.114 to 69.660. With RF-DETR-H inputs, both learned variants score below no completion on full-timeline GS-HOTA.

\begin{appresultstable}
\captionof{table}{\textbf{Ball reconstruction from Gen coordinates.} XYZ and XY distances and absolute height errors use valid ground truth with finite predictions. Coverage and success rates (SR) use all valid GT positions. Missing predictions count as failures for SR.}
\label{tab:ball_full}
\setlength{\tabcolsep}{2pt}
\begin{tabular*}{\linewidth}{@{\extracolsep{\fill}}llrrrrrrrrrr@{}}
\toprule
 & & & \multicolumn{4}{c}{XYZ error (m)} & \multicolumn{2}{c}{Components (m)} & \multicolumn{3}{c}{SR (\%)}\\
\cmidrule(lr){4-7}\cmidrule(lr){8-9}\cmidrule(lr){10-12}
Frames & Completion & Cov. (\%) & Mean & RMSE & Median & P90 & XY mean & $z$ MAE & 0.5\,m & 1\,m & 2\,m\\
\midrule
Court view & All variants & 100.000 & 0.6130 & 0.9553 & 0.4533 & 1.1029 & 0.5481 & 0.1971 & 55.958 & 87.503 & 97.514\\
\midrule
\multirow{4}{*}{Full timeline} & None & 92.044 & 0.6130 & 0.9553 & 0.4533 & 1.1029 & 0.5481 & 0.1971 & 51.506 & 80.542 & 89.756\\
 & Interpolation & 99.624 & 0.7439 & 1.2685 & 0.4820 & 1.3940 & 0.6755 & 0.2180 & 51.913 & 82.312 & 94.145\\
 & Supp (B) & 99.624 & 0.7046 & 1.1632 & 0.4791 & 1.3018 & 0.6380 & 0.2099 & 52.292 & 83.379 & 95.234\\
 & Supp (L) & 99.624 & 0.7082 & 1.1789 & 0.4789 & 1.3064 & 0.6411 & 0.2111 & 52.325 & 83.313 & 95.103\\
\midrule
\multirow{4}{*}{Non-court view} & None & 0.000 & -- & -- & -- & -- & -- & -- & 0.000 & 0.000 & 0.000\\
 & Interpolation & 95.270 & 2.3333 & 3.1728 & 1.7198 & 4.6241 & 2.2221 & 0.4713 & 5.119 & 22.251 & 55.158\\
 & Supp (B) & 95.270 & 1.8168 & 2.5887 & 1.2608 & 3.5724 & 1.7293 & 0.3653 & 9.882 & 35.661 & 68.846\\
 & Supp (L) & 95.270 & 1.8647 & 2.6804 & 1.2825 & 3.6247 & 1.7698 & 0.3813 & 10.294 & 34.832 & 67.205\\
\bottomrule
\end{tabular*}
\end{appresultstable}

\noindent\textbf{Ball accuracy at equal coverage.}
All three methods recover 17,122 of 17,972 valid non-court-view ball positions. Base raises SR@1\,m from 22.25\% for interpolation to 35.66\% and lowers mean XYZ error from 2.33 to 1.82\,m.

\clearpage
\subsection{Effect of Player Track Associations}
\label{app:golden_results}

To control for clip selection in Table~\ref{tab:all_frames_golden_tracker}, we score automatic and human-curated tracks on the same 45 clips, five per test game. Curation reconnects player fragments and fixes team groups for completion. Both conditions retain the original box observations and predicted jersey attributes for scoring (Section~\ref{app:golden_protocol}).

\begin{appresultstable}
\captionof{table}{\textbf{Automatic and human-curated tracks on the same 45 clips.} Scores cover the full timeline. Within each column group, the change from no completion measures the gain with that group's input tracks. $^\dagger$Ground-truth ball conditioning.}
\label{tab:app_same45}
\setlength{\tabcolsep}{2pt}
\begin{tabular*}{\linewidth}{@{\extracolsep{\fill}}llrrrrrrrr@{}}
\toprule
 & & \multicolumn{4}{c}{Automatic tracks} & \multicolumn{4}{c}{Human-curated tracks}\\
\cmidrule(lr){3-6}\cmidrule(lr){7-10}
Coordinates & Completion & XY-HOTA & GS-HOTA & XY-IDF1 & GS-IDF1 & XY-HOTA & GS-HOTA & XY-IDF1 & GS-IDF1\\
\midrule
\multirow{4}{*}{Gen} & None & 68.309 & 60.457 & 79.064 & 68.577 & 74.514 & 65.667 & 86.855 & 74.395\\
 & Interpolation & 65.873 & 58.517 & 76.096 & 65.943 & 74.451 & 65.495 & 85.831 & 73.411\\
 & Supp (B) & 68.416 & 60.640 & 78.207 & 67.719 & 78.554 & 68.979 & 89.001 & 76.210\\
 & Supp (L) & 68.941 & 61.028 & 78.609 & 68.007 & 79.298 & 69.563 & 89.521 & 76.674\\
\midrule
\multirow{4}{*}{RF-DETR-H} & None & 53.554 & 47.143 & 69.718 & 60.177 & 57.732 & 50.888 & 76.027 & 64.940\\
 & Interpolation & 50.896 & 45.040 & 65.829 & 56.811 & 56.810 & 50.190 & 73.634 & 63.015\\
 & Supp (B)$^{\dagger}$ & 51.357 & 45.497 & 66.359 & 57.360 & 57.441 & 50.627 & 74.294 & 63.491\\
 & Supp (L)$^{\dagger}$ & 51.559 & 45.603 & 66.674 & 57.574 & 57.280 & 50.529 & 74.289 & 63.560\\
\bottomrule
\end{tabular*}
\end{appresultstable}

\noindent With Gen inputs, Large improves GS-HOTA over no completion by 0.571 points on automatic tracks and by 3.897 points on curated tracks. GS-IDF1 falls by 0.570 points with automatic tracks and rises by 2.279 with curated tracks. Identity-aware scoring still uses the predicted team and jersey number. Of the 450 curated tracks, 449 have the correct predicted team and 383 have both attributes correct.

\begin{appresultstable}
\captionof{table}{\textbf{Position recovery with each player's identity held fixed.} Each target was missing before completion. All methods shown cover all targets. Distances are in meters and SR@1\,m is a percentage. The two learned RF-DETR-H variants use ground-truth ball conditioning.}
\label{tab:app_fixed_identity}
\begin{tabular*}{\linewidth}{@{\extracolsep{\fill}}lrrrrrrrr@{}}
\toprule
 & \multicolumn{4}{c}{Gen (37,165 player positions)} & \multicolumn{4}{c}{RF-DETR-H (37,198 player positions)}\\
\cmidrule(lr){2-5}\cmidrule(lr){6-9}
Completion & Mean & RMSE & P90 & SR@1\,m & Mean & RMSE & P90 & SR@1\,m\\
\midrule
Interpolation & 2.5752 & 4.0601 & 6.7367 & 39.368 & 5.8889 & 16.9949 & 13.0399 & 27.246\\
Supp (B) & 1.4039 & 2.0723 & 3.3564 & 55.442 & 2.4691 & 3.4267 & 5.7139 & 30.397\\
Supp (L) & 1.3144 & 2.0167 & 2.9595 & 58.130 & 2.5058 & 3.5158 & 5.6801 & 30.389\\
\bottomrule
\end{tabular*}
\end{appresultstable}

\noindent Requiring the recovered position to belong to the designated player also favors learned completion. With Gen inputs, Large places 58.13\% of missing positions within 1\,m of the correct player, compared with 39.37\% for interpolation (Table~\ref{tab:app_fixed_identity}).

\subsection{Detailed Tactic Recognition Results}
\label{app:tactic_results}

CourtNet-Tactic uses Gen trajectories before completion. On the 392 CourtBench-Tactic clips, passes have the highest F1 under both matching protocols. Requiring correct participants has the largest effect on handoffs, whose F1 falls from 57.14 to 36.02 (Table~\ref{tab:tactic_recognition_full}).

\begin{appresultstable}
\captionof{table}{\textbf{Precision, recall and F1 on CourtBench-Tactic} (\%). Both event boundaries must match within 1\,s. Identity-aware matching also requires the correct player in each role. The five classes contain 1,310 reference events, of which 1,258 have resolved participants.}
\label{tab:tactic_recognition_full}
\begin{tabular*}{\linewidth}{@{\extracolsep{\fill}}lrrrrrr@{}}
\toprule
& \multicolumn{3}{c}{Event-only} & \multicolumn{3}{c}{Identity-aware}\\
\cmidrule(lr){2-4}\cmidrule(lr){5-7}
Event & P & R & F1 & P & R & F1\\
\midrule
On-ball screen & 49.18 & 64.75 & 55.90 & 32.79 & 43.17 & 37.27\\
Handoff & 68.66 & 48.94 & 57.14 & 43.28 & 30.85 & 36.02\\
Pass & 78.54 & 59.38 & 67.63 & 64.97 & 52.51 & 58.08\\
2-point shot & 43.15 & 65.62 & 52.07 & 35.62 & 54.17 & 42.98\\
3-point shot & 57.89 & 68.75 & 62.86 & 49.28 & 58.52 & 53.51\\
\midrule
Micro-average & 62.47 & 61.37 & 61.92 & 50.00 & 50.95 & 50.47\\
\bottomrule
\end{tabular*}
\end{appresultstable}

\noindent Tightening the boundary tolerance to 0.5\,s on the same predictions lowers event-only micro-F1 from 61.92 to 37.66 and identity-aware micro-F1 from 50.47 to 30.68.

\end{document}